\documentclass[10pt,twocolumn,letterpaper]{article}

\usepackage[pagenumbers]{cvpr}

\usepackage{microtype}

\definecolor{cvprblue}{rgb}{0.21,0.49,0.74}
\usepackage[breaklinks,colorlinks,allcolors=cvprblue]{hyperref}

\def\confName{CVPR}
\def\confYear{2027}

\title{DriveDistill: A Unified Distillation Framework for Real-Time Autonomous Driving with Vision-Language-Action Models}

\author{
Xiangyu Huang \quad
Zhenlin Hua \quad
Qiaoan Shen\\
Han Zhou \quad
Shounak Sural \quad
Ragunathan Rajkumar\\[4pt]
Carnegie Mellon University\\[4pt]
{\tt\small \{xiangyuh, zhenlinh, qiaoans, hanzhou2, ssural, rajkumar\}@andrew.cmu.edu}
}

\usepackage{tikz}
\usetikzlibrary{arrows.meta,calc,positioning}
\usepackage{graphicx}
\usepackage{xcolor}
\usepackage{cuted}
\usepackage{caption}
\usepackage{subcaption}
\usepackage{float}

\usepackage{balance}
\begin{document}
\raggedbottom
\maketitle


\begin{abstract}
Vision-Language-Action (VLA) models enable autonomous driving with interpretable language reasoning, yet their computational demands hinder real-time deployment. We introduce \textbf{DriveDistill}, a unified distillation framework that preserves driving and reasoning capabilities in lightweight student models while decoupling time-critical action prediction from optional post-hoc language generation. Validated across two structurally distinct VLAs, SimLingo and OmniDrive, DriveDistill achieves \textbf{4.5$\times$} and \textbf{8.1$\times$} faster vision-language inference, respectively, while accelerating vision-only driving by up to \textbf{60.4$\times$} and \textbf{12.3$\times$} relative to full teacher inference. On Bench2Drive benchmark, the distilled vision-only SimLingo retains a driving score of \textbf{87.08} versus \textbf{87.75} for the teacher, achieving real-time inference at \textbf{17.48 ms/frame} while allowing post-hoc language explanation. Similarly, on nuScenes, the distilled OmniDrive maintains competitive planning performance while improving language commentary quality. These results establish DriveDistill as a generalizable framework for efficient autonomous driving across diverse VLA architectures while retaining comparable driving and language capabilities. Our code is available at \url{https://github.com/jehrenstonemann/DriveDistill}.
\end{abstract}
\vspace{-17pt}
\section{Introduction}
\label{sec:introduction}
\vspace{-5pt}
In recent years, end-to-end autonomous driving has evolved from vision-based policies~\cite{chen2020learning,wu2022trajectory,chitta2023transfuser} toward Vision-Language-Action (VLA) models that unify visual perception, semantic reasoning, and action prediction. Recent approaches such as DriveCoT~\cite{drivecot}, SimLingo~\cite{simlingo}, OmniDrive~\cite{omnidrive}, and AutoVLA~\cite{autovla} demonstrate promising capabilities in trajectory planning, scene understanding, and interpretable decision-making. By jointly supporting driving actions and natural-language explanations, these models offer a promising direction for transparent and intelligent autonomous driving.

However, the computational demands of large multimodal backbones and autoregressive language generation hinder real-time deployment. Existing distillation methods~\cite{latentvla,evodrivevla,driveteachvla} primarily focus on specific architectures or driving capabilities, often overlooking language preservation and cross-architecture adaptability. Moreover, offline distillation suffers from distribution shift: students encounter unfamiliar states during closed-loop driving and condition on their own generated prefixes during language reasoning. These challenges motivate an efficient, generalizable framework that preserves both driving and reasoning capabilities while addressing student-induced errors.

In this paper, we propose \textbf{DriveDistill},
a unified, architecture-adaptive VLA distillation
framework combining multi-level offline knowledge
transfer with on-policy refinement for driving and
language generation. By decoupling time-critical
action prediction from optional post-hoc reasoning,
DriveDistill substantially reduces inference latency
while retaining competitive driving and commentary
performance. Our main contributions are:

\begin{itemize}
    \item \textbf{Unified offline and on-policy distillation.}
    DriveDistill combines multi-level offline distillation
    of visual representations, driving features, trajectories,
    and language distributions with on-policy refinement. We demonstrate applicability across distinct VLA architectures and evaluation benchmarks, encompassing open-loop and closed-loop driving.

    \item \textbf{Multimodal on-policy distillation.}
    To the best of our knowledge, we are the first to
    unify on-policy distillation across both driving action
    prediction and language generation in autonomous-driving
    VLAs.

    \item \textbf{Decoupled post-hoc language explanations.}
    We introduce a separate language reasoning branch
    that generates driving commentary
    from logged observations without interfering with
    waypoint prediction or introducing additional latency
    into time-critical driving control.

    \item \textbf{Substantial inference acceleration.}
    DriveDistill achieves \textbf{4.5$\times$} and
    \textbf{8.1$\times$} faster vision-language inference
    on SimLingo and OmniDrive, respectively, with
    vision-only speedups reaching \textbf{60.4$\times$}
    and \textbf{12.3$\times$} over their full teachers,
    while preserving competitive driving and
    commentary performance.
\end{itemize}

\vspace{-6pt}
\section{Related Work}
\label{sec:related_work}
\vspace{-3pt}
\subsection{VLA Models for Autonomous Driving}
\label{sec:rw_vla}
\vspace{-2pt}
End-to-end autonomous driving has evolved from vision-based policies such as Learning by Cheating~\cite{chen2020learning}, TCP~\cite{wu2022trajectory}, TransFuser~\cite{chitta2023transfuser}, and InterFuser~\cite{shao2023safety} toward Vision-Language-Action (VLA) models that integrate semantic understanding and decision-making. Recent approaches, including DriveCoT~\cite{drivecot}, SimLingo~\cite{simlingo},
OmniDrive~\cite{omnidrive}, AutoVLA~\cite{autovla}, and OpenDriveVLA~\cite{opendrivevla}, leverage multimodal reasoning to improve scene understanding, trajectory planning, and driving interpretability. Despite these advances, large vision-language backbones and autoregressive generation introduce substantial inference overhead, limiting real-time deployment. Moreover, the diversity of VLA architectures complicates the development of general-purpose acceleration methods. DriveDistill addresses these challenges through a unified, architecture-adaptive distillation framework that enables lightweight driving policies while preserving optional post-hoc language reasoning.
\vspace{-1pt}
\subsection{Knowledge Distillation}
\label{sec:rw_distillation}
\vspace{-3pt}
Knowledge distillation (KD) transfers knowledge from large teacher models to compact students through output distribution matching~\cite{hinton2015distilling} or intermediate feature alignment~\cite{romero2015fitnets}. In autonomous driving, Learning by Cheating~\cite{chen2020learning} demonstrated the effectiveness of privileged teacher supervision for vision-based policies. More recently, LatentVLA~\cite{latentvla} transfers VLA capabilities to efficient vision-based networks, while EvoDriveVLA~\cite{evodrivevla} combines perceptual distillation with oracle-guided trajectory optimization. DriveTeach-VLA~\cite{driveteachvla} further introduces driving-aware visual distillation to strengthen spatial understanding. However, existing approaches primarily focus on perception or planning, often targeting specific architectures without jointly preserving language capabilities. DriveDistill instead unifies knowledge transfer across visual representations, intermediate driving features, action predictions, and language distributions, adapting to heterogeneous VLA architectures while maintaining both driving efficiency and reasoning capabilities.

\vspace{-3pt}
\subsection{On-Policy Distillation}
\label{sec:rw_onpolicy}
\vspace{-3pt}
Conventional offline distillation cannot fully account
for student-induced rollout mismatch, potentially
causing compounding errors during inference.
DAgger~\cite{ross2011dagger} addresses this challenge
through expert supervision on student-visited states.
In language generation, sequence-level
distillation~\cite{kim2016sequence} leverages
teacher-generated sequences, while Generalized Knowledge
Distillation (GKD)~\cite{agarwal2024gkd} introduces
on-policy supervision using student-generated sequences
to mitigate exposure bias.
However, existing approaches address driving
action prediction or language generation independently,
rather than jointly mitigating student-induced rollout
mismatch across both domains.
To the best of our knowledge, DriveDistill is the first
autonomous-driving VLA distillation framework to unify
on-policy refinement of closed-loop driving actions
and autoregressive language generation.
By leveraging teacher supervision on student-visited
driving states and student-generated language prefixes,
DriveDistill mitigates rollout mismatch in both domains while preserving driving and reasoning
capabilities.

\vspace{-6pt}
\section{Methodology}
\label{sec:method}
\vspace{-2pt}
\subsection{Framework Overview}
\vspace{-2pt}
\label{sec:method_overview}

\begin{figure*}[t]
    \centering
    \resizebox{0.9\textwidth}{!}{%
        \input{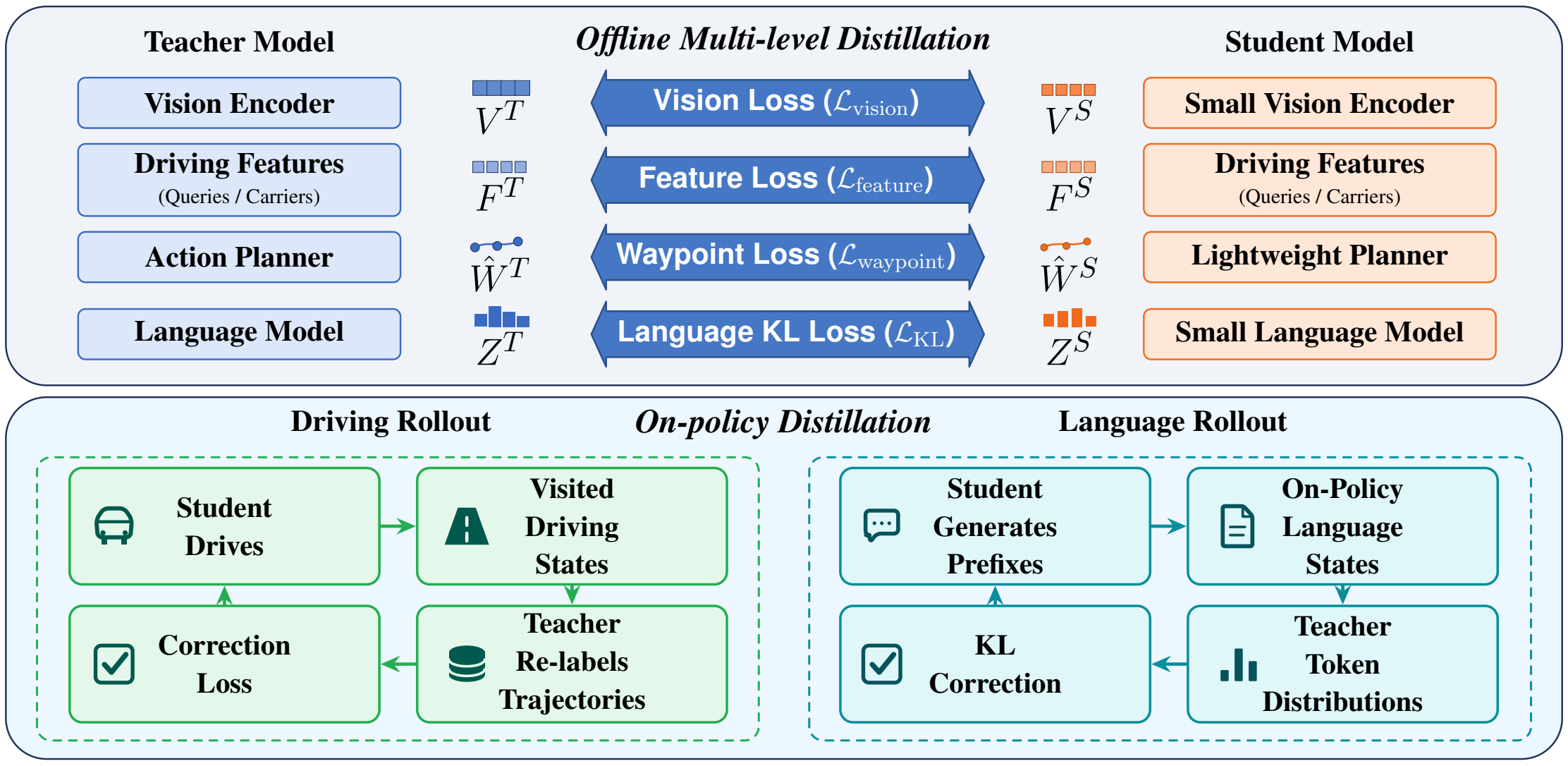}
    }
    \vspace{-6pt}
    \caption{Overview of DriveDistill. Offline losses align visual features, task-conditioned driving features (queries or carriers), trajectories, and language distributions. On-policy distillation further addresses
driving-state and language-prefix shift where the
corresponding rollout supervision is available.
Ground-truth supervision losses ($\mathcal{L}_{\mathrm{gt}}$
and $\mathcal{L}_{\mathrm{CE}}$) are omitted for clarity.}
    \label{fig:distillation_framework}
    \vspace{-17pt}
\end{figure*}

DriveDistill transfers the driving and language
capabilities of a large vision-language-action
(VLA) teacher $f_T$ into a compact student $f_S$
across multiple teacher architectures.
As illustrated in Fig.~\ref{fig:distillation_framework},
we distinguish four transferable signals:
visual tokens $V$, task-conditioned driving features
$F$ (query features in SimLingo and
object/map carriers in OmniDrive), predicted
waypoints $\hat{W}$, and language-token
distributions $P$.
SimLingo's query features directly support
route and waypoint prediction, whereas OmniDrive's
object/map carriers encode structured 3D scene
information for subsequent trajectory planning ~\cite{simlingo,omnidrive}. 
Given visual observations $x$, ego information $e$,
and route context $r$, the teacher supplies supervision
at the feature and output levels.
Lightweight alignment projections reconcile different
hidden dimensions and, where necessary, different
token lengths; thus, teacher and student need not share
the same backbone, planning representation, or
language model.

Training consists of two complementary components. \emph{Offline multi-level distillation} transfers the teacher's representations and predictions while retaining ground-truth driving and language supervision. \emph{On-policy distillation} subsequently addresses student-induced rollout mismatches: closed-loop student states can be relabeled by the teacher for driving correction, and student-generated language prefixes can be rescored for token-level distillation. These components are instantiated according to the available supervision and evaluation setting, rather than requiring identical training procedures for every VLA. 
Crucially, the student predicts future driving waypoints
through a lightweight, non-autoregressive planning path,
generating the entire trajectory in a single forward pass
without sequential token decoding. A separate language
model produces optional post-hoc explanations without
altering the predicted driving actions.

\vspace{-2pt}
\subsection{Offline Multi-level Distillation}
\label{sec:method_offline}
\vspace{-2pt}
\paragraph{Visual and driving-feature alignment.}
We denote the teacher and student visual tokens by
$V^T,V^S$ and driving features by $F^T,F^S$.
Since teacher and student architectures may differ
in token resolution, sequence length, and feature
dimensionality, direct feature-wise supervision is
not always feasible. We therefore introduce
architecture-specific student-to-teacher projections
$A_v,A_f$ and token alignment operations
$\Pi_v,\Pi_f$ to establish compatible feature
representations for distillation.
The feature-level objectives are
\begingroup
\setlength{\abovedisplayskip}{3pt}
\setlength{\abovedisplayshortskip}{3pt}
\setlength{\belowdisplayskip}{3pt}
\setlength{\belowdisplayshortskip}{3pt}
\begin{equation}
\begin{aligned}
\mathcal{L}_{\mathrm{vision}}
  &= \operatorname{MSE}\bigl(A_v(V^S),\Pi_v(V^T)\bigr),\\
\mathcal{L}_{\mathrm{feature}}
  &= \operatorname{MSE}\bigl(A_f(F^S),\Pi_f(F^T)\bigr).
\end{aligned}
\label{eq:feature_kd}
\end{equation}
\endgroup
Here $\operatorname{MSE}$ denotes the mean squared error
over aligned elements; the concrete alignment is model-dependent. The second objective is called \emph{query loss} for SimLingo and \emph{carrier loss} for OmniDrive. OmniDrive additionally aligns an encoded ego-state feature through $\mathcal{L}_{\mathrm{state}}$. Feature-level supervision complements output imitation by retaining the information required for downstream planning.

\vspace{-8pt}
\paragraph{Trajectory alignment and ground-truth supervision.}
Let $\hat{W}^{T},\hat{W}^{S}\in\mathbb{R}^{H\times 2}$ be teacher and student future trajectories and $W^{\mathrm{gt}}$ the annotated trajectory. With validity mask $m_h\in\{0,1\}$ and regression penalty $\rho$, we write
\vspace{-4pt}
\begin{equation}
\begin{aligned}
\mathcal{L}_{\mathrm{waypoint}}
  &=\frac{\sum_{h=1}^{H}m_h\,\rho(\hat W_h^S,\hat W_h^T)}{\sum_{h=1}^{H}m_h+\epsilon},\\
\mathcal{L}_{\mathrm{gt}}
  &=\frac{\sum_{h=1}^{H}m_h\,\rho(\hat W_h^S,W_h^{\mathrm{gt}})}{\sum_{h=1}^{H}m_h+\epsilon}.
\end{aligned}
\label{eq:traj_kd}
\vspace{-4pt}
\end{equation}
The implementation uses task-specific heads and penalties: SimLingo supervises speed and route waypoints through its driving adaptor, whereas OmniDrive uses masked Smooth-$L_1$ for six future trajectory points. Ground-truth supervision anchors the student to observed expert behavior, while the waypoint loss transfers the teacher's predictions.
\begin{table*}[t]
\centering
\caption{Teacher--student parameter comparison across
DriveDistill instantiations. M denotes millions of parameters.}
\label{tab:student_parameter_comparison}
\footnotesize
\setlength{\tabcolsep}{8pt}
\renewcommand{\arraystretch}{1.0}
\vspace{-5pt}
\begin{tabular}{@{}lccc@{}}
\hline
\textbf{Instantiation}
& \textbf{Teacher (M)}
& \shortstack[c]{\textbf{Student}\\\textbf{Vision Only (M)}}
& \shortstack[c]{\textbf{Student}\\\textbf{Vision + Language (M)}} \\
\hline
SimLingo
& 957.20
& 137.63 ($\boldsymbol{\downarrow 6.95\times}$)
& 535.22 ($\boldsymbol{\downarrow 1.79\times}$) \\

OmniDrive
& $7203{.}88$
& 111.74 ($\boldsymbol{\downarrow 64.47\times}$)
& 162.67 ($\boldsymbol{\downarrow 44.29\times}$) \\
\hline
\end{tabular}
\vspace{-10pt}
\end{table*}
\begin{figure*}[t]
    \centering
    \resizebox{0.86\textwidth}{!}{%
        \input{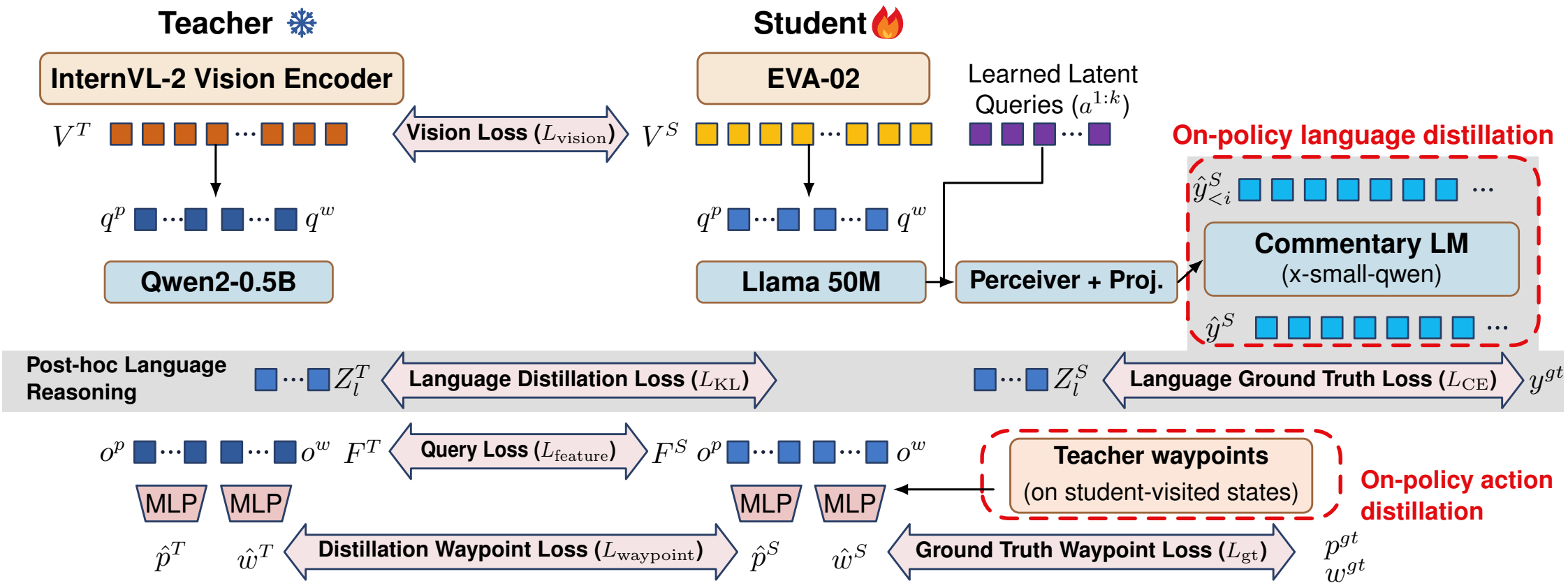}
    }
\vspace{-5pt}
\caption{Overview of DriveDistill-SimLingo.
Offline and on-policy distillation supervise driving
and post-hoc language reasoning.
Superscripts $T/S$ denote teacher/student;
$q^{p/w}$ and $o^{p/w}$ denote path/waypoint
queries and their output features, respectively;
$\hat p/\hat w$ denote predicted paths/waypoints,
and $Z_l$ denotes language logits.
The language branch is trained with the driving
policy frozen.}
    \label{fig:simlingo_architecture}
    \vspace{-15pt}
\end{figure*}
\vspace{-10pt}
\paragraph{Language supervision.}
For an annotated explanation $y=(y_1,\ldots,y_L)$, the student's autoregressive language branch is trained with ground-truth cross-entropy and teacher--student token-distribution distillation:
\vspace{-4pt}
\begingroup
\setlength{\belowdisplayskip}{3pt}
\setlength{\belowdisplayshortskip}{3pt}
\begin{equation}
\begin{aligned}
\mathcal{L}_{\mathrm{CE}}
  &=-\frac{1}{|\mathcal V|}\sum_{i\in\mathcal V}
    \log p_S(y_i\mid x,y_{<i}),\\
\mathcal{L}_{\mathrm{KL}}
  &=\frac{\tau^2}{|\mathcal V|}\sum_{i\in\mathcal V}
    D_{\mathrm{KL}}\!\left(
    p_T^{\tau}(\cdot\mid x,y_{<i})\,\|\,
    p_S^{\tau}(\cdot\mid x,y_{<i})\right),
\end{aligned}
\label{eq:language_kd}
\end{equation}
\endgroup
where $\mathcal V$ is the set of valid target positions and $\tau$ is the distillation temperature. SimLingo uses full-vocabulary teacher logits; OmniDrive caches the teacher's top-$k$ token probabilities and a residual-vocabulary mass, yielding a sparse approximation to the same KL objective.

The offline driving and language objectives are defined with nonnegative loss weights:
\begin{equation}
\begin{aligned}
\mathcal L_{\mathrm{drive}}^{\mathrm{off}}
 &=\lambda_{\mathrm{gt}}\mathcal L_{\mathrm{gt}}
 +\lambda_v\mathcal L_{\mathrm{vision}}
 +\lambda_f\mathcal L_{\mathrm{feature}}\\
 &\quad+\lambda_w\mathcal L_{\mathrm{waypoint}}
 +\lambda_s\mathcal L_{\mathrm{state}},\\
\mathcal L_{\mathrm{lang}}^{\mathrm{off}}
 &=\lambda_{\mathrm{CE}}\mathcal L_{\mathrm{CE}}
 +\lambda_{\mathrm{KL}}\mathcal L_{\mathrm{KL}}.
\end{aligned}
\label{eq:offline_total}
\end{equation}

The state term applies to OmniDrive; SimLingo has no separate state-feature KD term. In both deployments, we train the driving backbone
first and subsequently freeze it while training the
separate post-hoc language branch so that adding commentary does not alter the driving policy.
\vspace{-2pt}
\subsection{On-policy Distillation}
\vspace{-3pt}
\label{sec:method_onpolicy}
Offline distillation relies on a fixed data distribution,
whereas deployment exposes the student to its own
driving states and generated language prefixes,
introducing student-induced rollout mismatches.
To address this limitation, we introduce on-policy
distillation as a second stage following
offline multi-level distillation. Inspired by expert
relabeling under policy-induced states~\cite{ross2011dagger}
and on-policy language distillation~\cite{agarwal2024gkd},
this stage refines the student using teacher supervision
on its own driving states and generated language prefixes. Similar to offline distillation, on-policy action distillation occurs before training its language branch.
\vspace{-6pt}
\paragraph{On-policy action distillation.}
For closed-loop driving, the student first executes
its policy $\pi_S$ in the CARLA~\cite{carla}
simulator and records observations from its
visited-state distribution $d_{\pi_S}$. The frozen teacher subsequently predicts a trajectory $\hat W^T(x)$ for each selected recorded observation; it does not control the simulator during collection. We penalize student--teacher trajectory disagreement
on eligible on-policy samples:
\begingroup
\setlength{\abovedisplayskip}{3pt}
\setlength{\abovedisplayshortskip}{3pt}
\setlength{\belowdisplayskip}{3pt}
\setlength{\belowdisplayshortskip}{3pt}
\begin{equation}
\mathcal L_{\mathrm{act}}^{\mathrm{on}}
=\frac{1}{|\mathcal B|}
\sum_{x\in\mathcal B}g(x)\,\delta(x),
\label{eq:action_onpolicy}
\end{equation}
\endgroup
where $g(x)=\mathbf{1}_{\mathrm{on}}(x)
\,\mathbf{1}[\delta(x)\geq\eta]$ and
$\delta(x)=\rho(\hat W^S(x),\hat W^T(x))$
denotes student--teacher disagreement. The gate $g(x)$ selects teacher-disagreement corrections and the full-batch normalization prevents sparse corrections from dominating optimization. 
In SimLingo, speed and route heads are gated independently. Ground-truth supervision is retained exclusively on offline
samples, while teacher-guided action correction is applied
to student-visited states. The resulting refinement objective is
\begingroup
\setlength{\abovedisplayskip}{3pt}
\setlength{\abovedisplayshortskip}{3pt}
\setlength{\belowdisplayskip}{3pt}
\setlength{\belowdisplayshortskip}{3pt}
\begin{equation}
\mathcal{L}_{\mathrm{drive}}^{\mathrm{on}}
=
\lambda_{\mathrm{gt}}\mathcal{L}_{\mathrm{gt}}
+
\lambda_{\mathrm{act}}\mathcal{L}_{\mathrm{act}}^{\mathrm{on}}.
\label{eq:drive_onpolicy_total}
\end{equation}
\endgroup

\begin{figure*}[t]
    \centering
    \resizebox{0.9\textwidth}{!}{%
        \input{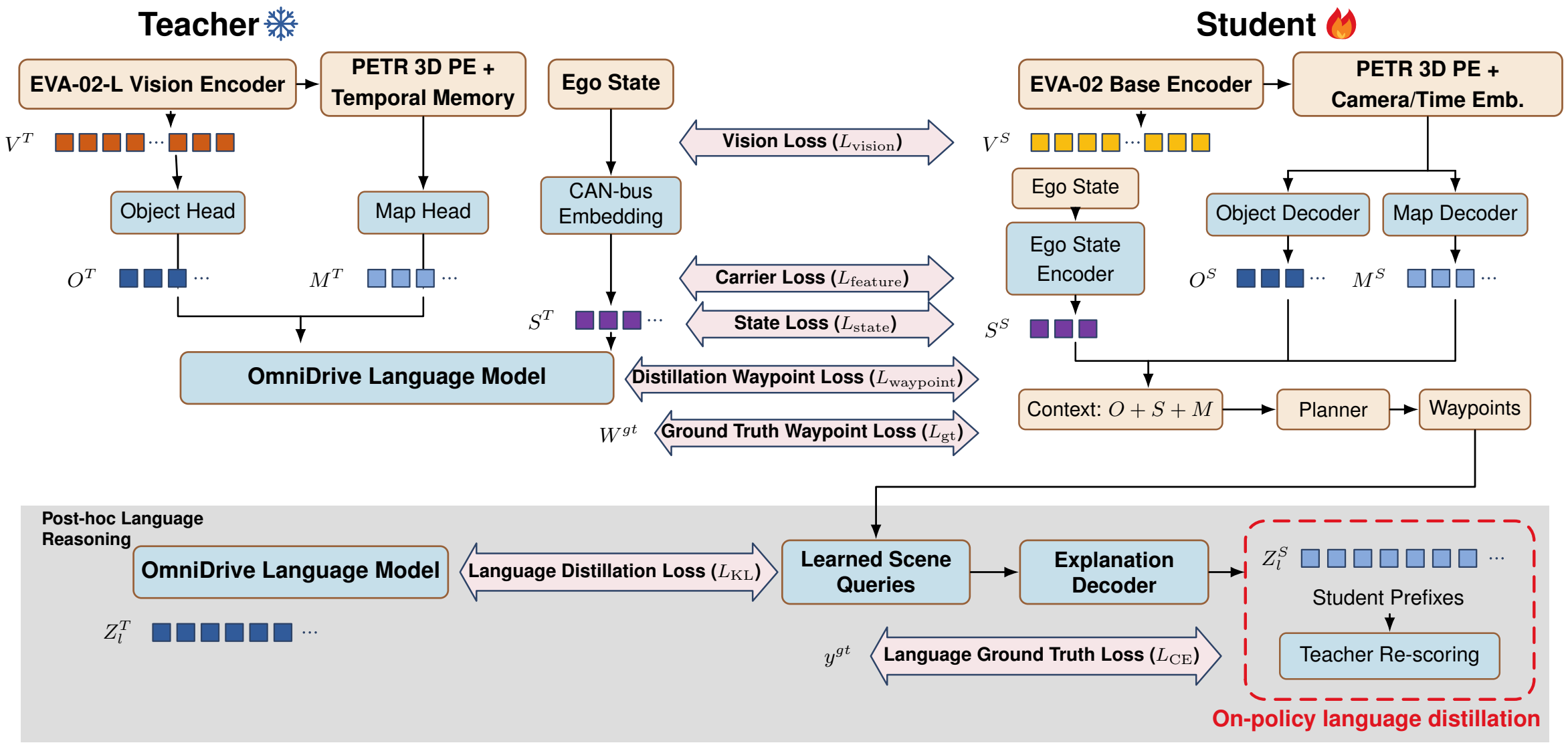}
    }
\vspace{-10pt}
\caption{Overview of DriveDistill-OmniDrive.
Superscripts $T/S$ denote teacher/student;
$V$, $O$, $M$, and $S$ denote visual, object-carrier,
map-carrier, and ego-state features, respectively;
$Z_l$ denotes language logits.
Offline distillation aligns features and trajectories,
while post-hoc language distillation keeps the driving
policy frozen. On-policy action correction is not
performed on open-loop nuScenes.}

    \label{fig:omnidrive_architecture}
    \vspace{-5pt}
\end{figure*}
\vspace{-17pt}
\paragraph{On-policy language distillation.}
During on-policy language refinement, we retain
ground-truth cross-entropy supervision and introduce
an additional KL objective that aligns teacher and
student language distributions conditioned on
student-generated prefixes. Offline KL supervision
may also be retained, depending on the architecture.
The combined refinement objective is
\vspace{-3pt}
\begingroup
\setlength{\abovedisplayskip}{3pt}
\setlength{\abovedisplayshortskip}{3pt}
\setlength{\belowdisplayskip}{3pt}
\setlength{\belowdisplayshortskip}{3pt}
\begin{equation}
\mathcal{L}_{\mathrm{lang}}^{\mathrm{on}}
=
\mathcal{L}_{\mathrm{CE}}
+
\lambda_{\mathrm{KL}}\mathcal{L}_{\mathrm{KL}}
+
\lambda_{\mathrm{on}}\mathcal{L}_{\mathrm{KL}}^{\mathrm{on}}.
\label{eq:language_total}
\end{equation}
\endgroup

During autoregressive generation, the student
conditions each prediction on its own generated
history $\hat{y}_{<i}^{S}$ rather than the
ground-truth prefix. We therefore generate student
continuations and have the frozen teacher evaluate
the same prefixes. The on-policy KL objective is
defined as $\mathcal{L}_{\mathrm{KL}}^{\mathrm{on}}
=\frac{\tau^2}{|\mathcal{V}_{\mathrm{on}}|}
\sum_{i\in\mathcal{V}_{\mathrm{on}}}
D_{\mathrm{KL}}\!\left(
p_T^\tau(\cdot\mid x,\hat{y}_{<i}^{S})
\,\|\,
p_S^\tau(\cdot\mid x,\hat{y}_{<i}^{S})
\right)$,
where $\mathcal{V}_{\mathrm{on}}$ denotes valid
student-generated token positions and $\tau$
is the distillation temperature.

\subsection{Generalizations across Teacher Models}
\label{sec:method_deployment}
\vspace{-5pt}
To demonstrate that DriveDistill applies across different VLA architectures, we design two compact, architecture-specific students: a query-based student for SimLingo and a 3D carrier-based student for OmniDrive. 

Both replace computationally expensive teacher components with lightweight vision encoders and dedicated driving planners, while retaining optional post-hoc language generation through separate decoders. Table~\ref{tab:student_parameter_comparison} compares their parameter footprints. For SimLingo, the driving-only student is 6.95$\times$ smaller than the teacher, while the full vision-language student is 1.79$\times$ smaller. For OmniDrive, the vision-only and vision-language
students contain approximately 111.74M and 162.67M
parameters, respectively, compared with a teacher exceeding 7B parameters. The following subsections detail the student designs and distillation procedures that enable these reductions.

\begin{table*}[t]
\centering
\caption{Results between SimLingo and
DriveDistill-SimLingo on Bench2Drive.
All latency measurements use an NVIDIA A40 GPU.}
\vspace{-5pt}
\label{tab:simlingo_quantitative}
\small
\setlength{\tabcolsep}{5pt}
\renewcommand{\arraystretch}{1.0}
\begin{tabular*}{\textwidth}{@{\extracolsep{\fill}}llccccc@{}}
\hline
\textbf{Method}
& \textbf{Modality}
& \textbf{Driving Score $\uparrow$}
& \textbf{Success (\%) $\uparrow$}
& \textbf{Commentary $\uparrow$}
& \textbf{Time (ms) $\downarrow$}
& \textbf{Speedup $\uparrow$} \\
\hline
SimLingo
& Vision + Language
& \textbf{87.75} & \textbf{70.91} & \textbf{85.35}
& 1055.23 & 1.0$\times$ \\

DriveDistill-SimLingo
& Vision + Language\textsuperscript{*}
& 87.08 & 65.91 & 81.42
& 233.05 & 4.5$\times$ \\

DriveDistill-SimLingo
& Vision Only\textsuperscript{*}
& 87.08 & 65.91 & --
& \textbf{17.48} & \textbf{60.4$\times$} \\
\hline
\end{tabular*}

\vspace{0.3em}
\parbox{\textwidth}{%
\footnotesize
\textsuperscript{*} Both student inference modes use the
same driving planner; the post-hoc language branch
does not change driving predictions.
}
\vspace{-25pt}
\end{table*}

\begin{table*}[t]
\centering
\vspace{-5pt}
\caption{Results between OmniDrive
and DriveDistill-OmniDrive on nuScenes. 
All latency measurements use an NVIDIA A40 GPU.}
\vspace{-5pt}
\label{tab:omnidrive_quantitative}
\footnotesize
\setlength{\tabcolsep}{4pt}
\renewcommand{\arraystretch}{1.0}

\textbf{Driving Performance}
\vspace{0.3em}
\begin{tabular*}{\textwidth}{@{\extracolsep{\fill}}llcccccccc@{}}
\hline
\textbf{Method}
& \textbf{Modality}
& \multicolumn{4}{c}{\textbf{L2 (m)} $\downarrow$}
& \multicolumn{4}{c}{\textbf{Collision (\%)} $\downarrow$} \\
\cline{3-6}\cline{7-10}
& & \textbf{1s} & \textbf{2s}
& \textbf{3s} & \textbf{Avg.}
& \textbf{1s} & \textbf{2s}
& \textbf{3s} & \textbf{Avg.} \\
\hline
OmniDrive
& Vision + Language
& \textbf{0.14} & \textbf{0.29}
& \textbf{0.55} & \textbf{0.33}
& \textbf{0.00} & \textbf{0.13}
& 0.78 & \textbf{0.30} \\

DriveDistill-OmniDrive
& Vision + Language\textsuperscript{*}
& 0.15 & 0.31 & 0.57 & 0.34
& 0.02 & 0.22 & \textbf{0.68} & 0.31 \\

DriveDistill-OmniDrive
& Vision Only\textsuperscript{*}
& 0.15 & 0.31 & 0.57 & 0.34
& 0.02 & 0.22 & \textbf{0.68} & 0.31 \\
\hline
\end{tabular*}

\vspace{0.3em}
\textbf{Commentary Quality and Inference Speed}

\vspace{0.3em}

\begin{tabular*}{\textwidth}{@{\extracolsep{\fill}}llccccc@{}}
\hline
\textbf{Method}
& \textbf{Modality}
& \textbf{ROUGE-L $\uparrow$}
& \textbf{Token F1 $\uparrow$}
& \textbf{BLEU-4 $\uparrow$}
& \textbf{Time (ms) $\downarrow$}
& \textbf{Speedup $\uparrow$} \\
\hline
OmniDrive
& Vision + Language
& 0.2244 & 0.3664 & 0.0601
& 4760.55 & 1.0$\times$ \\

DriveDistill-OmniDrive
& Vision + Language
& \textbf{0.2439} & \textbf{0.3911}
& \textbf{0.0796}
& 590.88 & 8.1$\times$ \\

DriveDistill-OmniDrive
& Vision Only
& -- & -- & --
& \textbf{385.85} & \textbf{12.3$\times$} \\
\hline
\end{tabular*}

\vspace{0.4em}
\parbox{\textwidth}{%
\footnotesize
\textsuperscript{*} Both student inference modes share the
same driving planner; the post-hoc language branch
does not alter driving predictions.
}
\vspace{-10pt}
\end{table*}

\vspace{-5pt}
\subsubsection{DriveDistill-SimLingo}
\label{sec:method_simlingo}
\vspace{-3pt}
SimLingo~\cite{simlingo} uses an InternVL2-1B backbone
~\cite{internvl,internvl2model}, consisting of an InternViT
vision encoder and a Qwen2-0.5B language model~\cite{qwen2}.
As illustrated in Fig.~\ref{fig:simlingo_architecture},
we replace these components with an EVA-02-Base vision
encoder~\cite{eva02} and a lightweight 12-layer,
512-dimensional Llama-style driving transformer~\cite{llama}.
The student processes visual features alongside speed,
route, and learned driving-query tokens, producing driving
features that are decoded into speed and route waypoints
through separate MLP heads. We distill the teacher's
knowledge at three levels: visual representations,
driving-query features, and predicted waypoints, while
retaining ground-truth waypoint supervision.

For language reasoning, we introduce a separate post-hoc
commentary branch that does not interfere with the driving
path. A two-layer Perceiver compresses the student's visual
features into 64 latent tokens, which are combined with
projected driving features to condition a 14-layer,
1024-dimensional language decoder. Language training
combines ground-truth cross-entropy with teacher--student
KL distillation. To further refine the student, on-policy
action distillation uses teacher-predicted waypoints at
student-visited CARLA states, while on-policy language
distillation aligns teacher and student token distributions
conditioned on student-generated prefixes.

\begin{figure*}[t]
    \centering
    \begin{subfigure}[t]{0.39\textwidth}
        \centering
        \includegraphics[width=\linewidth]{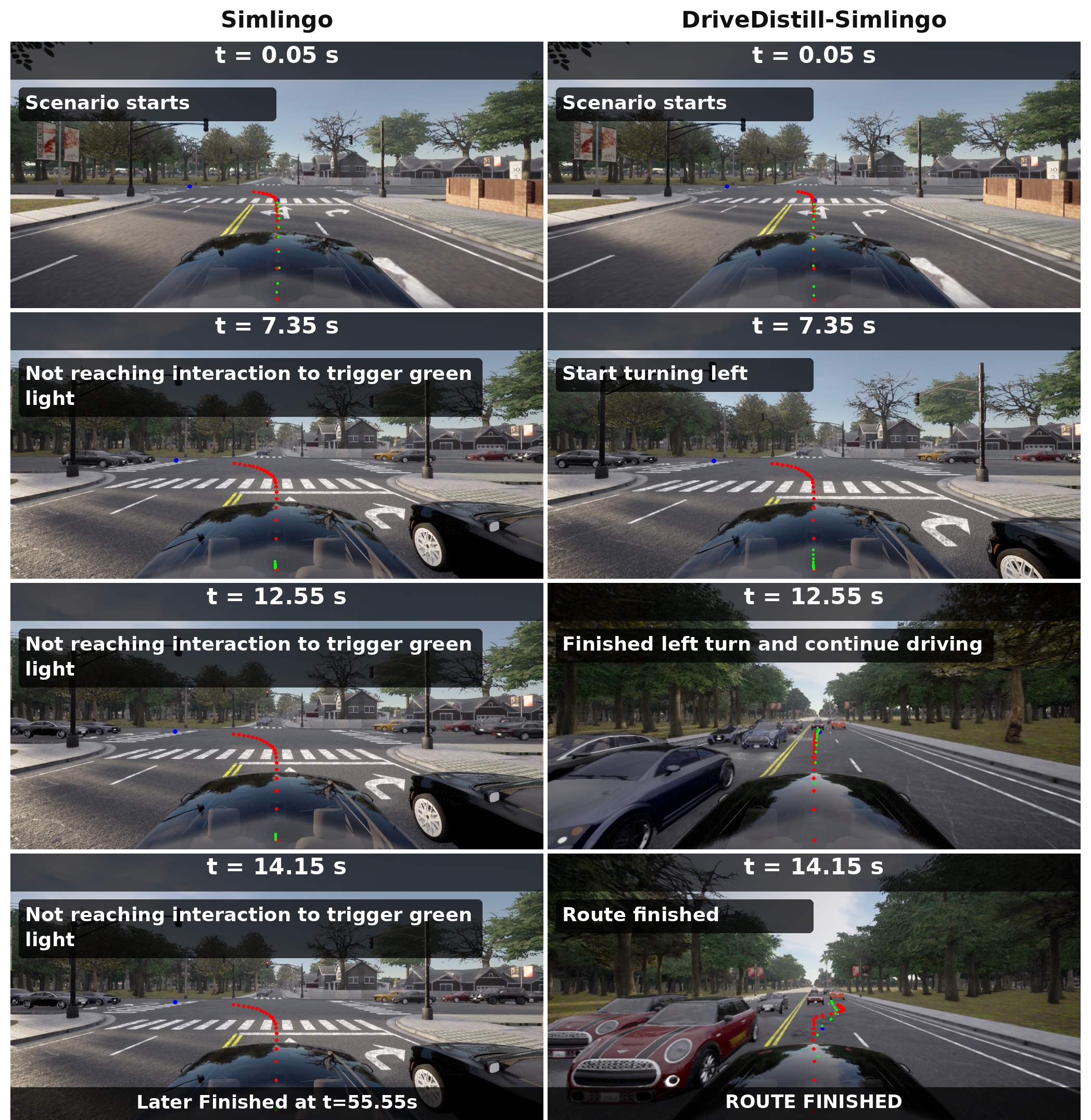}
        \caption{Signalized left turn at a red-light-controlled intersection.}
        \label{fig:qualitative_signalized_turn}
    \end{subfigure}
    \hspace{0.02\textwidth}
    \begin{subfigure}[t]{0.39\textwidth}
        \centering
        \includegraphics[width=\linewidth]{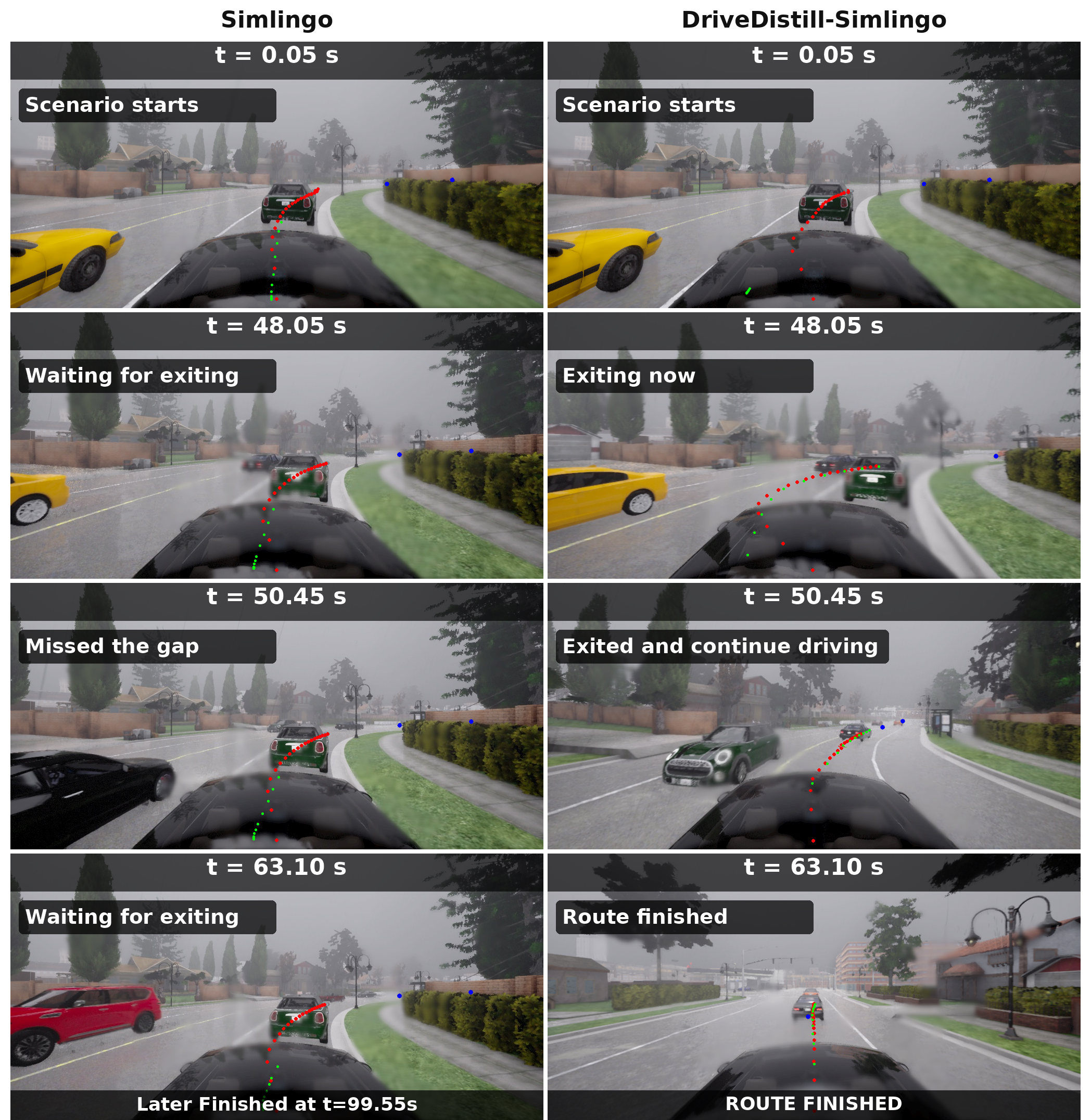}
        \caption{Exiting parking spot.}
        \label{fig:qualitative_merging}
    \end{subfigure}
    \vspace{-5pt}
    \caption{Qualitative comparison of SimLingo and
    DriveDistill-SimLingo for the closed-loop Bench2Drive dataset in CARLA.
    The student completes both routes earlier than
    the teacher while responding effectively to
    surrounding traffic and road structure.}
    \label{fig:qualitative_driving}
    \vspace{-10pt}
\end{figure*}

\vspace{-4pt}
\subsubsection{DriveDistill-OmniDrive}
\vspace{-3pt}
\label{sec:method_omnidrive}

OmniDrive~\cite{omnidrive} employs 3D-aware perception
and a large language model for driving planning and reasoning.
As illustrated in Fig.~\ref{fig:omnidrive_architecture},
the Omni-Q teacher uses an EVA-02-L vision encoder~\cite{eva02},
PETR-based 3D positional encoding~\cite{petr}, and temporal
object/map heads~\cite{streampetr} to extract structured
scene representations. These representations, together
with encoded ego-state information, condition the
OmniDrive language model for planning and reasoning.

We construct a lightweight student using an EVA-02-Base
vision encoder with PETR-style 3D positional encoding
and camera/temporal embeddings. Separate two-layer
transformer decoders extract 256 object carriers and
256 map carriers, while an ego-state encoder produces
a compact state representation. The resulting object,
map, and state features are combined into a unified
driving context, which is processed by a four-layer,
512-dimensional transformer planner to predict six
future waypoints over a three-second horizon.
We distill the teacher's knowledge through visual,
object/map carrier, ego-state, and waypoint alignment,
while retaining ground-truth waypoint supervision.

For language reasoning, we introduce a separate post-hoc
explanation branch while keeping the driving backbone
frozen. A two-layer resampler with 32 learned scene
queries aggregates object/map features, ego-state
information, and predicted waypoints to condition
a six-layer, 512-dimensional language decoder.
Language training combines ground-truth cross-entropy
with offline teacher--student KL distillation.
On-policy language distillation further refines the
decoder by having the frozen teacher evaluate
student-generated prefixes. Unlike SimLingo, OmniDrive
does not perform on-policy action distillation because
nuScenes~\cite{nuscenes} provides open-loop driving data
rather than closed-loop student-visited states.
\begin{figure*}[t]
    \centering
    \begin{subfigure}[t]{0.215\textwidth}
        \centering
        \includegraphics[width=\linewidth]{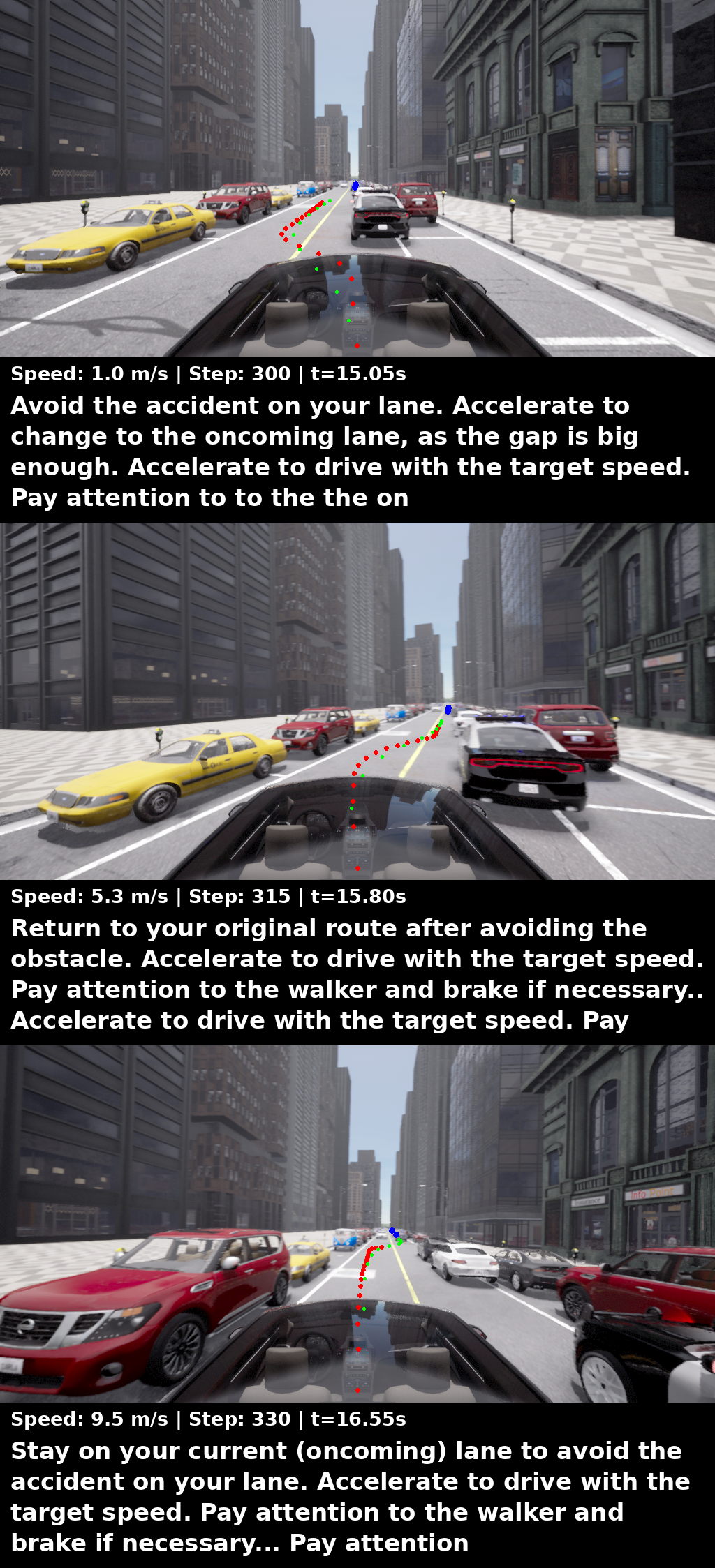}
        \caption{Passing an accident.}
        \label{fig:commentary_accident}
    \end{subfigure}
    \hspace{0.01\textwidth}
    \begin{subfigure}[t]{0.215\textwidth}
        \centering
        \includegraphics[width=\linewidth]{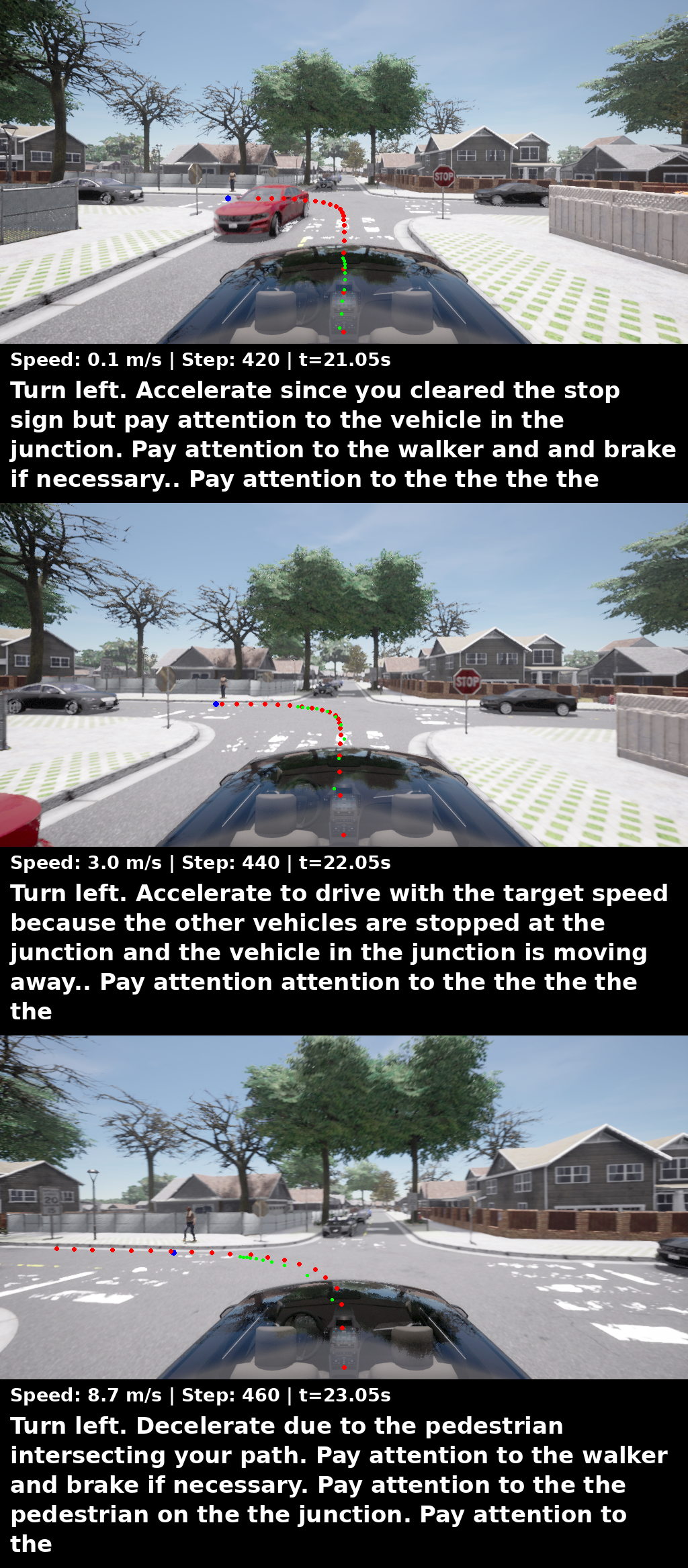}
        \caption{Turning with pedestrian crossing.}
        \label{fig:commentary_pedestrian}
    \end{subfigure}
    \hspace{0.01\textwidth}
    \begin{subfigure}[t]{0.215\textwidth}
        \centering
        \includegraphics[width=\linewidth]{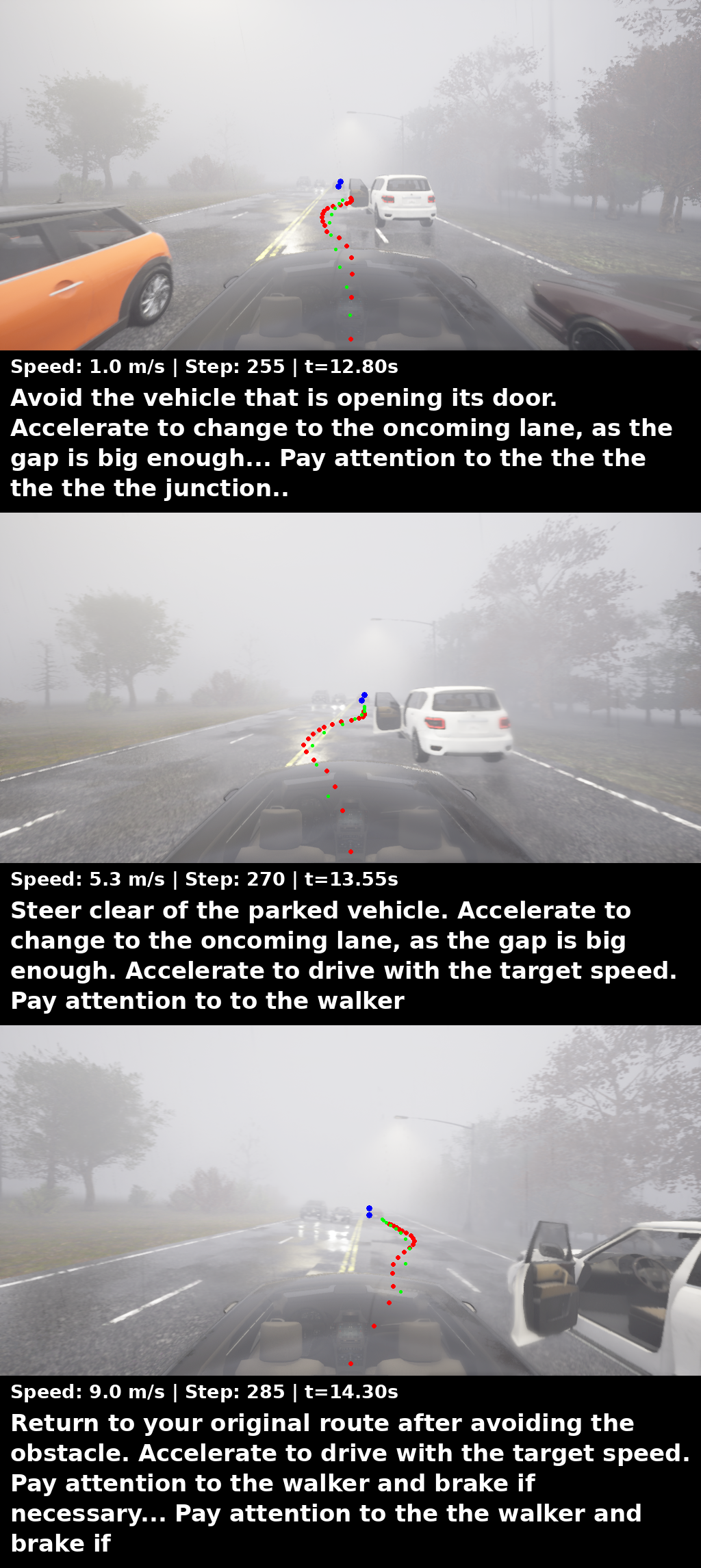}
        \caption{Passing car with opened door.}
        \label{fig:commentary_open_door_case}
    \end{subfigure}
    \hspace{0.01\textwidth}
    \begin{subfigure}[t]{0.215\textwidth}
        \centering
        \includegraphics[width=\linewidth]{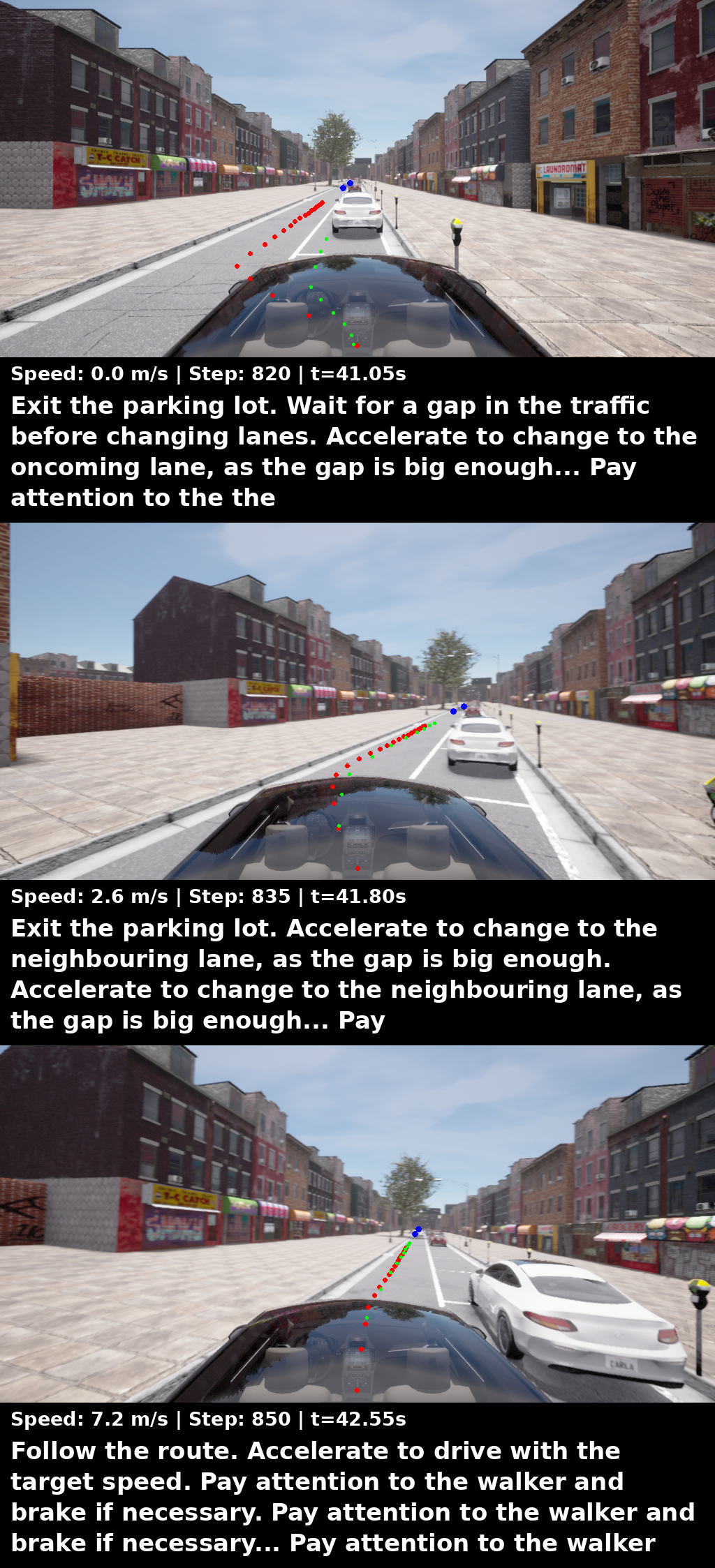}
        \caption{Exiting a parking spot.}
        \label{fig:commentary_parking_exit}
    \end{subfigure}
\vspace{-5pt}
    \caption{Representative post-hoc commentary examples from DriveDistill-SimLingo under safety-critical driving scenarios. The generated comments capture the intended maneuver, surrounding context, and salient risk factors. Raw model outputs are shown.}
    \label{fig:qualitative_commentary}
    \vspace{-15pt}
\end{figure*}
\vspace{-8pt}
\section{Experimental Evaluation}
\vspace{-3pt}
\subsection{Quantitative Results}
\label{sec:quantitative}
\vspace{-4pt}
\paragraph{DriveDistill-SimLingo.}
On Bench2Drive~\cite{bench2drive}, driving performance is measured by
Driving Score (infraction-penalized route completion)
and Success Rate (the percentage of successfully
completed routes), while commentary quality score is
evaluated by DeepSeek Flash~\cite{deepseekflash} based on content-similarity of the first
20 generated words against ground-truth commentary,
following SimLingo's LLM-as-a-judge protocol. DriveDistill-SimLingo achieves a
\textbf{4.5$\times$ speedup} in vision-language
inference and a \textbf{60.4$\times$ speedup}
in vision-only driving relative to the full teacher
(Table~\ref{tab:simlingo_quantitative}).
This acceleration is enabled by replacing the
large vision-language backbone with a compact
vision encoder and lightweight driving transformer,
while moving autoregressive commentary generation
to a separate, optional branch.
The distilled student achieves a driving score of
87.08 versus 87.75 for the teacher and retains
95.4\% of its commentary quality, which indicate that the student still preserves competitive closed-loop driving performance with substantially
lower inference cost.
Furthermore, its driving predictions remain
unchanged when language generation is enabled,
demonstrating that interpretability can be
maintained without additional latency in the
time-critical driving path.
\vspace{-16pt}
\paragraph{DriveDistill-OmniDrive.}
Following OmniDrive's nuScenes open-loop planning
evaluation, we measure driving performance using
L2 displacement error and collision rate over
1--3-second prediction horizons, while evaluating
generated commentary against ground-truth text
using ROUGE-L, Token F1, and BLEU-4.
Despite replacing the large teacher backbone
with a compact scene representation and
dedicated trajectory planner, the student
closely matches the teacher's planning accuracy,
with average L2 displacement error increasing
only from 0.33\,m to 0.34\,m
(Table~\ref{tab:omnidrive_quantitative}).
At the 3-second horizon, the collision rate
decreases from 0.78\% to 0.68\%.
Meanwhile, inference is accelerated by
\textbf{8.1$\times$} with language generation
and \textbf{12.3$\times$} in vision-only mode.
Beyond preserving planning performance,
the student surpasses the teacher
across all three commentary metrics:
ROUGE-L, Token F1, and BLEU-4.
These results indicate that substantial model
compression can preserve structured driving
representations while improving the quality
of generated explanations.

Results on SimLingo and OmniDrive
demonstrate DriveDistill's generalizability
across distinct VLA architectures and evaluation
settings. The framework enables substantial
inference acceleration while retaining
competitive driving performance and language
reasoning capabilities.

\begin{table*}[t]
\centering

\caption{Cumulative ablation of offline and on-policy
knowledge distillation. SimLingo employs both
on-policy action and language distillation, whereas
OmniDrive applies only the latter,
leaving its driving performance equal between
the final two settings.}

\label{tab:ablation_cumulative}
\vspace{-6pt}
\footnotesize
\setlength{\tabcolsep}{4pt}
\renewcommand{\arraystretch}{1.0}

\textbf{(a) DriveDistill-SimLingo (Bench2Drive)}
\vspace{0.3em}

\begin{tabular*}{\textwidth}{@{\extracolsep{\fill}}lccccc@{}}
\hline
\textbf{Setting}
& \shortstack[c]{\textbf{Offline} \textbf{KD}}
& \shortstack[c]{\textbf{On-policy} \textbf{KD}}
& \shortstack[c]{\textbf{Commentary} \textbf{quality $\uparrow$}}
& \shortstack[c]{\textbf{Driving} \textbf{score $\uparrow$}}
& \shortstack[c]{\textbf{Success}\textbf{(\%) $\uparrow$}} \\
\hline
GT only
& -- & -- & 77.45 & 82.02 & 58.64 \\

+ Offline KD
& $\checkmark$ & --
& 79.36 & 85.35 & 64.55 \\

+ On-policy KD
& $\checkmark$ & $\checkmark$
& \textbf{81.42} & \textbf{87.08}
& \textbf{65.91} \\
\hline
\end{tabular*}

\vspace{0.4em}
\textbf{(b) DriveDistill-OmniDrive (nuScenes)}
\vspace{0.3em}

\scriptsize
\setlength{\tabcolsep}{2.5pt}
\renewcommand{\arraystretch}{1.0}

\begin{tabular*}{\textwidth}{@{\extracolsep{\fill}}lcc*{9}{c}@{}}
\hline
& &
& \multicolumn{6}{c}{\textbf{Driving Performance}}
& \multicolumn{3}{c}{\textbf{Commentary Quality}} \\
\cline{4-9}\cline{10-12}
\textbf{Setting}
& \shortstack[c]{\textbf{Offline}\\\textbf{KD}}
& \shortstack[c]{\textbf{On-policy}\\\textbf{KD}}
& \multicolumn{3}{c}{\textbf{L2 (m) $\downarrow$}}
& \multicolumn{3}{c}{\textbf{Collision (\%) $\downarrow$}}
& \textbf{ROUGE-L $\uparrow$}
& \textbf{Token F1 $\uparrow$}
& \textbf{BLEU-4 $\uparrow$} \\
\cline{4-6}\cline{7-9}
& & &
\textbf{1s} & \textbf{2s} & \textbf{3s}
& \textbf{1s} & \textbf{2s} & \textbf{3s}
& & & \\
\hline
GT only
& -- & --
& 0.19 & 0.40 & 0.73
& 0.04 & 0.27 & 0.98
& 0.2362 & 0.3864 & 0.0696 \\

+ Offline KD
& $\checkmark$ & --
& 0.15 & 0.31 & 0.57
& 0.02 & 0.22 & 0.68
& 0.2384 & 0.3905 & 0.0750 \\

+ On-policy KD
& $\checkmark$ & $\checkmark$
& 0.15 & 0.31 & 0.57
& 0.02 & 0.22 & 0.68
& \textbf{0.2439}
& \textbf{0.3911}
& \textbf{0.0796} \\
\hline
\end{tabular*}
\vspace{-15pt}
\end{table*}

\vspace{-1pt}
\subsection{Qualitative Results}
\vspace{-2pt}
\subsubsection{Driving Performance}

Figure~\ref{fig:qualitative_driving} compares SimLingo
and DriveDistill-SimLingo in two representative closed-loop scenarios.

In Fig.~\ref{fig:qualitative_signalized_turn}, both
vehicles start from the same position.
At 7.35s, DriveDistill-SimLingo has already
initiated the left turn, whereas SimLingo has yet
to reach the intersection sufficiently to trigger
the green light. CARLA traffic lights are designed to turn green only when the ego vehicle reaches the intersection. By 12.55s, the student has
completed the turn and resumed driving, while the
teacher remains waiting at the intersection.
DriveDistill-SimLingo completes the route 3.93$\times$ faster than SimLingo, illustrating the advantage of
responsive decision-making in time-sensitive
traffic scenarios.

In Fig.~\ref{fig:qualitative_merging}, the
vehicle must identify a suitable gap in passing
traffic to exit a parking spot.
At 48.05s, DriveDistill-SimLingo initiates
the exit maneuver, while SimLingo remains stationary.
The student's faster prediction enables timely
responses to available traffic gaps, whereas
delayed decision-making can cause the teacher to
miss such opportunities as additional vehicles
approach. At 50.45s, the student has
successfully exited and resumed driving, while
the teacher continues waiting for another gap.
Consequently, DriveDistill-SimLingo completes
the route 36.45 seconds earlier
than SimLingo.

These examples qualitatively illustrate the practical
benefits of efficient inference in closed-loop driving.
By decoupling time-critical action prediction from
autoregressive language generation and employing
a lightweight driving backbone, DriveDistill reduces
decision-making latency and enables more responsive
interactions with dynamic traffic. Such responsiveness
is particularly important in scenarios where feasible
maneuvers depend on transient traffic conditions
and delayed decisions may result in missed opportunities
and prolonged route completion.

\vspace{-6pt}
\subsubsection{Commentary Skill}
\vspace{-3pt}
We demonstrate the offline language explainability of
DriveDistill-SimLingo by generating language comments
from logged driving observations in safety-critical
scenarios. During real-time closed-loop control, the
lightweight driving branch predicts waypoints without
invoking the full language reasoning module, thereby
avoiding additional inference latency. If an explanation
is needed after a failure or during later analysis, the
logged frames preceding the event can be passed to the
language reasoning branch offline to generate post-hoc
comments describing the driving context, the intended
maneuver, and potential risk factors.

Figure~\ref{fig:qualitative_commentary} shows four
representative cases: passing an accident on a two-way
road, turning while a pedestrian is crossing, passing
a vehicle with an opened door, and exiting a parking
spot into traffic. In each case, the retrieved comments
identify the key scene elements and produce action-oriented
descriptions such as changing lanes, steering around
an obstacle, slowing or braking for pedestrians, and
waiting for or exploiting an appropriate traffic gap
when entering the roadway. The comments therefore
provide semantically meaningful explanations of what
the vehicle is doing and why the maneuver is necessary.

This language capability enables efficient post-hoc
interpretation of autonomous driving behavior without
compromising real-time performance. It can support
failure analysis, debugging, and qualitative inspection
by revealing the model's understanding of the scene,
its intended response, and the safety considerations
underlying each maneuver.
\vspace{-3pt}
\subsection{Ablation Studies}
\vspace{-3pt}
We investigate the complementary contributions of
offline and on-policy distillation across both
architectures. The ground-truth-only (GT only)
baseline uses ground-truth waypoint supervision
and language cross-entropy without teacher
distillation. Table~\ref{tab:ablation_cumulative}
presents the cumulative effects of introducing
each distillation stage.
\vspace{-10pt}
\paragraph{DriveDistill-SimLingo.}
Offline multi-level distillation consistently improves
driving performance, route completion, and commentary
quality over ground-truth supervision alone,
demonstrating the benefit of transferring intermediate
representations and output-level knowledge from the
teacher. Subsequent on-policy refinement provides
additional gains across all three metrics, suggesting
that correcting student-induced driving states and
language prefixes complements offline supervision
by addressing discrepancies encountered during
closed-loop execution and autoregressive generation.
\vspace{-20pt}
\paragraph{DriveDistill-OmniDrive.}
Offline distillation yields substantial improvements
in trajectory prediction and collision metrics,
highlighting the importance of transferring
structured 3D-aware scene representations alongside
trajectory supervision. On-policy language refinement
further improves all reported commentary metrics
without changing driving performance, as the planner
remains frozen. This demonstrates that student-prefix
supervision can enhance language generation independently
of trajectory planning, extending the benefits of
on-policy distillation to architectures evaluated
under open-loop driving settings.

\vspace{-6pt}
\section{Conclusion}
\vspace{-5pt}
Vision-Language-Action (VLA) models have demonstrated
promising capabilities for autonomous driving, yet
their reliance on computationally expensive
vision-language backbones poses significant challenges
for real-time deployment. In this work, we presented DriveDistill, a unified,
architecture-adaptive distillation framework
that achieves significantly faster inference speed for VLAs. 
By combining multi-level offline knowledge
transfer with on-policy refinement and
decoupling time-critical driving from
post-hoc language reasoning, DriveDistill
substantially reduces inference latency
while preserving competitive driving
performance and language reasoning capabilities.
Our vision-language students
achieve \textbf{4.5$\times$} and \textbf{8.1$\times$}
inference speedups over their respective teachers.
These results demonstrate that efficient VLA
deployment is achievable across heterogeneous
architectures without requiring a shared
backbone or sacrificing the ability to
generate interpretable driving commentary.
\vspace{-20pt}
\paragraph{Limitations and Future Work.}
Our evaluation is limited to closed-loop simulation
on Bench2Drive and open-loop planning on the real-world nuScenes dataset.
Robustness, safety, and end-to-end latency on real
vehicles remain unverified. Similar to findings from LLM literature, in certain cases, generated reasoning quality for VLAs does not necessarily translate to the generated actions. 
Further studies are needed to evaluate the robustness of commentary quality necessary to produce good driving actions.
Moreover, integration of distilled VLA models into real-world autonomous vehicle driving stacks should be studied to understand the implications of DriveDistill.
Future work should evaluate long-tail scenarios involving
rare interactions, work zones and adverse weather.
Towards achieving this goal, one can explore uncertainty-guided and OOD-guided
data curation and model generalization. Furthermore, AI agent-guided distillation to learn compact student models from large teachers can be explored.

{
    \balance
    \small
    \bibliographystyle{ieeenat_fullname}
    \bibliography{main}
}

\clearpage
\nobalance
\clearpage
\appendix
\setcounter{figure}{0}
\setcounter{table}{0}
\setcounter{equation}{0}

\renewcommand{\thefigure}{A\arabic{figure}}
\renewcommand{\thetable}{A\arabic{table}}
\renewcommand{\theequation}{A\arabic{equation}}

\renewcommand{\theHfigure}{appendix.\arabic{figure}}
\renewcommand{\theHtable}{appendix.\arabic{table}}
\renewcommand{\theHequation}{appendix.\arabic{equation}}
\renewcommand{\thesection}{A\arabic{section}}

\twocolumn[
    \begin{center}
        \Large\textbf{Appendix}
    \end{center}
    \vspace{1em}
]

This appendix provides additional details
to support the reproducibility and qualitative evaluation
of DriveDistill.

\section{Evaluation Metrics}
\label{sec:rationale}
\subsection{Bench2Drive Closed-loop Evaluation}

\subsubsection{CARLA Setting}

We evaluate driving performance in CARLA 0.9.15 using the
full 220-route Bench2Drive benchmark~\cite{bench2drive},
covering 44 interactive scenario types across 12 towns
and 23 weather configurations. All models are evaluated
using the same \texttt{bench2drive\_split} route definitions,
which specify the route waypoints, weather conditions,
and scenario configurations.

Each route is evaluated once in closed loop, with identical
agent and controller settings across checkpoints.
For reproducibility, we fix the Traffic Manager random seed
to $42$ using \texttt{--traffic-manager-seed=42} and set
\texttt{PYTHONHASHSEED=42}, while retaining the remaining
benchmark defaults.

For student evaluation, we instantiate the model using
\texttt{distill\_custom\_timm.yaml} and load checkpoint
weights strictly, requiring no missing or unexpected keys.
The driving evaluations disable language generation,
ensuring that performance is measured using the
vision-only planning path.

\subsubsection{Driving Performance}

We report Driving Score (DS) and Success Rate (SR). Both metrics are computed
over the same $N=220$ validated route records using the
Bench2Drive scoring implementation.

\paragraph{Driving Score.}

For route $i$, let $R_i \in [0,100]$ denote the percentage of
the route completed, and let $P_i$ denote the accumulated
infraction penalty multiplier. The route driving score is
\begin{equation}
    D_i = \max(R_i P_i, 0).
\end{equation}
The benchmark driving score is the arithmetic mean of the
individual route scores:
\begin{equation}
    \mathrm{DS}
    = \frac{1}{N}\sum_{i=1}^{N} D_i.
\end{equation}
The penalty multiplier begins at 1. Each recorded discrete
infraction multiplies it by the corresponding factor:
\begin{center}
\begin{tabular}{lc}
\hline
Infraction & Factor \\
\hline
Collision with a pedestrian & 0.50 \\
Collision with another vehicle & 0.60 \\
Collision with static scene geometry & 0.65 \\
Red-light violation & 0.70 \\
Stop-sign violation & 0.80 \\
Scenario timeout & 0.70 \\
Failure to yield to an emergency vehicle & 0.70 \\
\hline
\end{tabular}
\end{center}
Repeated infractions compound multiplicatively. For example,
a route with 100\% completion, one vehicle collision, and one
red-light violation receives
$100 \times 0.60 \times 0.70 = 42$.

The evaluator also applies a percentage-based penalty for
travel outside the permitted route lanes. For an event whose
reported outside-lane percentage is $q$, the multiplier is
$1-q/100$. Minimum-speed infractions are recorded but do not
reduce DS during evaluation.

\paragraph{Success Rate.}

Success Rate follows the exact rule of Bench2Drive. A route is successful only if
its terminal status is \texttt{Completed} or \texttt{Perfect}
and every infraction list is empty, with the sole exception
of \texttt{min\_speed\_infractions}.

Let $s_i$ be the terminal status of route $i$, and let
$\mathcal{I}_{i,k}$ denote its list of infractions of type $k$.
Define $\mathcal{K}_{\mathrm{succ}}$ as the set of all infraction
types excluding \texttt{min\_speed\_infractions}.
The success indicator is
\begin{equation}
\begin{aligned}
S_i ={}&
\mathbf{1}\!\left[
s_i \in \{\mathrm{Completed},\mathrm{Perfect}\}
\right] \\
&\cdot
\mathbf{1}\!\left[
\forall k\in\mathcal{K}_{\mathrm{succ}},
\ |\mathcal{I}_{i,k}|=0
\right].
\end{aligned}
\end{equation}
We report success rate as a percentage:
\begin{equation}
\mathrm{SR}
= \frac{100}{N}\sum_{i=1}^{N} S_i.
\end{equation}

DS and SR consequently describe complementary properties:
DS measures progress after applying infraction penalties,
whereas SR measures the fraction of routes satisfying the
benchmark's strict completion-and-infraction criterion.

\subsubsection{Commentary Performance}
\label{sec:supp_simlingo_commentary}

\paragraph{Evaluation protocol and data.}
Following SimLingo~\cite{simlingo}, we evaluate commentary
quality on a common set of annotated driving observations.
Each observation is associated with
an RGB image, ego-vehicle measurements, navigation context,
and a reference commentary describing the appropriate driving
behavior. The evaluation compares predictions for corresponding
frames. The teacher and the final student are
evaluated on exactly the same 4,574 observations, in the same
order, with identical reference commentaries.

\paragraph{Commentary generation.}
Following SimLingo~\cite{simlingo}, the teacher generates
commentary conditioned on the visual observation and a textual
prompt containing the current vehicle speed, navigation
instructions, and the question ``What should the ego do next?''
DriveDistill-SimLingo uses the separate post-hoc language
branch described in the main paper.

For evaluation, both models use greedy autoregressive decoding
with batch size $1$. Given the conditioning representation
$C_i^m$ for model $m\in\{T,S\}$, the token generated at
step $t$ is
\begin{equation}
    \hat{y}_{i,t}^{m}
    = \arg\max_{v\in\mathcal{V}_m}
    p_m\!\left(v\mid C_i^m,\hat{y}_{i,<t}^{m}\right),
\end{equation}
where $\mathcal{V}_m$ denotes the model's vocabulary and
$\hat{y}_{i,<t}^{m}$ represents its previously generated tokens.
Decoding uses temperature $0$ without stochastic sampling and
terminates upon generating an end-of-sequence (EOS) token
or reaching the maximum of $30$ newly generated tokens.
No ground-truth language prefixes are used during generation.
The student decoder employs key--value caching to avoid
recomputing the full prefix at each decoding step.

\paragraph{LLM-as-a-judge evaluation.}
We assess semantic agreement between each generated commentary
and its corresponding reference using the LLM-as-a-judge protocol
introduced in SimLingo~\cite{simlingo}. It allows semantically similar
comments to receive high scores despite differences in wording
or sentence structure. We preserve SimLingo's original scoring
prompt. The judge
receives the following system instruction and user prompt,
where the bracketed fields are replaced by the reference and
prediction texts:
\begin{quote}
\small
\textbf{System:} an evaluator who rates my answer based on the correct answer

\textbf{User:} Rate my answer based on the correct answer out of 100, with higher scores indicating that the answer is closer to the correct answer. Just rate the similarity of the content not the sentence structure. If the content is completely different rate with 0. You should be accurate to single digits like 62, 78, 41, etc. Output the number only. This is the correct answer: \texttt{[reference]} This is my answer: \texttt{[prediction]}
\end{quote}

Let $y_i^{\mathrm{gt}}$ be the reference commentary and
$\hat{y}_i^m$ be the decoded prediction of model $m$.
Predictions are decoded with \texttt{skip\_special\_tokens=True}.
No additional text cleanup is applied to the prediction. To standardize the
amount of generated text presented to the judge, we retain only
the first 20 whitespace-separated words of the prediction.
For a decoded sequence of $K_i^m$ words, this operation is
\begin{equation}
    \mathcal{T}_{20}(\hat{y}_i^m) =
    (w_{i,1}^m, \ldots, w_{i,\min(20,K_i^m)}^m).
\end{equation}
Predictions shorter than 20 words are retained in full.
This truncation operates on decoded words, not language-model
subword tokens, and is distinct from the token-generation budget
used in inference latency measurements. The judge receives the
reference and the truncated prediction as text; it does not
receive the corresponding camera image or the predicted driving
trajectory.

We use DeepSeek Flash~\cite{deepseekflash} in place of the
GPT-4o judge used in the original SimLingo implementation. Thinking
mode is disabled, and the judge temperature is set to 0.6.
The judge model, prompt, temperature, text preprocessing,
and evaluation observations are held fixed between the teacher
and the final student. Each prediction receives one accepted
integer score; we do not average multiple judge judgments.
Let $\mathcal{J}_{\theta}$ denote the judge under this configuration. The score for frame $i$ is
\begin{equation}
    s_i^m = \mathcal{J}_{\theta}\!\left(
        y_i^{\mathrm{gt}},
        \mathcal{T}_{20}(\hat{y}_i^m)\right),
    \qquad s_i^m \in \{0,\ldots,100\}.
\end{equation}
For the common set of $N_c=4{,}574$ scored evaluation frames, the
commentary quality score (CQ) is the arithmetic mean
\begin{equation}
    \mathrm{CQ}_m = \frac{1}{N_c}
    \sum_{i=1}^{N_c} s_i^m.
\end{equation}

\subsection{nuScenes Open-loop Evaluation}
\label{sec:supp_nuscenes_eval}

\subsubsection{Evaluation Setting}
We evaluate DriveDistill-OmniDrive on the official validation split of nuScenes v1.0-trainval~\cite{nuscenes}, using
recorded sensor observations and annotations rather than a
closed-loop simulator. The evaluation manifest follows the
official scene split and is indexed by nuScenes sample tokens.

For each sample, the student receives six surround-view camera
images (front, front-left, front-right, back, back-left, and
back-right) over three keyframes: the current frame and two
preceding frames. Temporal history does not cross scene
boundaries; missing initial history is padded and masked.
Student images are deterministically cropped to the same field
of view as OmniDrive and resized to
$224\times224$ pixels, with camera intrinsics adjusted
accordingly. Camera calibration, ego-motion information, and
navigation-command/CAN-bus state are also provided as model
inputs. No LiDAR point clouds are used as student visual inputs.

Following OmniDrive~\cite{omnidrive}, each prediction consists
of six two-dimensional ego-frame positions at future times
$t_k=0.5k$ seconds, $k=1,\ldots,6$, spanning three seconds. We evaluate only
samples with all six ground-truth future positions available.
The model does not execute its proposed trajectory: neither
predicted actions nor collisions alter subsequent recorded frames.

\subsubsection{Driving Performance}
We report open-loop displacement error (L2, in meters) and
object-collision rate (in percent) at one-, two-, and
three-second horizons. Let
$\hat{\mathbf{w}}_{i,k},\mathbf{w}^{\mathrm{gt}}_{i,k}
\in\mathbb{R}^2$ denote the predicted and annotated ego
positions of sample $i$ at future step $k$. Let $\mathcal{D}$
be the set of evaluated samples and $N=|\mathcal{D}|$.

\paragraph{L2 displacement error.}
For horizon $h\in\{1,2,3\}$ seconds, the evaluator computes
the mean Euclidean position error over the first $2h$
future waypoints, then averages equally over evaluation samples:
\begin{equation}
\mathrm{L2}(h)=
\frac{1}{N}
\sum_{i\in\mathcal{D}}
\frac{1}{2h}
\sum_{k=1}^{2h}
\left\|
\hat{\mathbf{w}}_{i,k}
-\mathbf{w}^{\mathrm{gt}}_{i,k}
\right\|_2.
\end{equation}
The reported
average displacement error is
\begin{equation}
\mathrm{L2}_{\mathrm{avg}}
=\frac{1}{3}\sum_{h=1}^{3}\mathrm{L2}(h).
\end{equation}

\paragraph{Object-collision rate.}
At each future step, the evaluator constructs an oriented
rectangular ego-vehicle footprint along the predicted
trajectory and checks its intersection with the future
bounding boxes of surrounding vehicles. Vehicle trajectories
are obtained by following nuScenes annotation chains for
vehicles present in the current keyframe. Pedestrians and other nonvehicle classes are not included
in this object-collision evaluation.

Let $c^{\mathrm{pred}}_{i,k}\in\{0,1\}$ indicate whether the
predicted ego footprint intersects any tracked vehicle at
future step $k$. The evaluator applies the same collision
test to the annotated ego trajectory, producing
$c^{\mathrm{gt}}_{i,k}$. Following the implemented protocol,
only predicted collisions absent from the ground-truth
trajectory at the corresponding step are counted:
\begin{equation}
\tilde{c}_{i,k}
=
c^{\mathrm{pred}}_{i,k}
\left(1-c^{\mathrm{gt}}_{i,k}\right).
\end{equation}

A sample is considered colliding at horizon $h$ if at least
one such collision occurs within the first $2h$ future steps.
Let $\mathcal{D}_{\mathrm{col}}$ denote the samples evaluated
for collisions and $N_{\mathrm{col}}=|\mathcal{D}_{\mathrm{col}}|$.
The collision rate is
\begin{equation}
\mathrm{Col}(h)=
\frac{100}{N_{\mathrm{col}}}
\sum_{i\in\mathcal{D}_{\mathrm{col}}}
\mathbb{I}\left[
\max_{1\leq k\leq 2h}
\tilde{c}_{i,k}=1
\right],
\end{equation}
where $\mathbb{I}[\cdot]$ is the indicator function.
The factor of $100$ expresses collision rate as a percentage.
The average collision rate is
\begin{equation}
\mathrm{Col}_{\mathrm{avg}}
=
\frac{1}{3}
\sum_{h=1}^{3}\mathrm{Col}(h).
\end{equation}

\subsubsection{Commentary Quality}

\paragraph{Evaluation protocol.}
Following OmniDrive~\cite{omnidrive}, commentary is evaluated
against the ground-truth driving explanations from the
nuScenes validation annotations. Each reference is obtained
from the \texttt{action} field of the corresponding
\texttt{desc/val/<sample\_token>.json} file.
The OmniDrive teacher is prompted with
``You are driving in [city]. What should be your next
action and why?''

Both models generate commentary autoregressively using
greedy decoding without stochastic sampling.
The teacher uses a maximum of 192 newly generated tokens,
while the student uses at most 191 tokens, excluding the
initial beginning-of-sequence token. Generation terminates
upon producing an end-of-sequence token or reaching the
maximum length. Special tokens are removed during decoding.


\paragraph{Evaluation metrics.}
We report ROUGE-L, Token F1, and BLEU-4, following the
evaluation implementation. Predictions and references
are converted to lowercase, newlines are replaced with
spaces, and words are separated by whitespace. No stemming
or punctuation removal is applied.

Let $p_i$ and $r_i$ denote the tokenized prediction and
reference for sample $i$, with lengths $P_i$ and $R_i$,
respectively. Let $L_i$ be the length of their longest
common subsequence, and let $O_i$ be their clipped
unigram overlap:
\begin{equation}
O_i = \sum_w
\min\left(c_i^p(w),c_i^r(w)\right),
\end{equation}
where $c_i^p(w)$ and $c_i^r(w)$ are the occurrences of
word $w$ in the prediction and reference.

ROUGE-L and Token F1 are computed per sample and averaged
over the $N$ evaluated samples:
\begin{equation}
\begin{aligned}
\mathrm{ROUGE\mbox{-}L}
&= \frac{1}{N}\sum_{i=1}^{N}
\frac{2L_i}{\max(1,P_i+R_i)},\\
\mathrm{Token\ F1}
&= \frac{1}{N}\sum_{i=1}^{N}
\frac{2O_i}{\max(1,P_i+R_i)}.
\end{aligned}
\end{equation}

BLEU-4 is computed at the corpus level. Let $M_n$ and
$Q_n$ denote the total clipped matching and predicted
$n$-gram counts, respectively, for $n\in\{1,2,3,4\}$.
Using add-one smoothing, the modified precision is
$q_n=(M_n+1)/(Q_n+1)$. The final score is
\begin{equation}
\mathrm{BLEU\mbox{-}4}
=
\mathrm{BP}\exp\left(
\frac{1}{4}\sum_{n=1}^{4}\log q_n
\right),
\end{equation}
where the brevity penalty is
\begin{equation}
\mathrm{BP}
=
\min\left(
1,\exp\left(1-\frac{R}{\max(1,P)}\right)
\right),
\end{equation}
with $P=\sum_i P_i$ and $R=\sum_i R_i$ denoting
the total predicted and reference token counts.
All three metrics range from 0 to 1, with higher
values indicating greater agreement with the reference.

\section{Implementation Details}
\label{sec:implementation}

Table~\ref{tab:implementation_weights} summarizes the
loss coefficients used in both DriveDistill instantiations.

\begin{table}[H]
\centering
\small
\setlength{\tabcolsep}{6pt}
\begin{tabular}{@{}lcc@{}}
\toprule
Loss coefficient & SimLingo & OmniDrive \\
\midrule
\multicolumn{3}{@{}l}{\textit{Offline driving}} \\
$\lambda_{\mathrm{gt}}$ & 1.0 & 1.0 \\
$\lambda_v$ & 0.5 & 1.0 \\
$\lambda_f$ & 0.5 & 1.0 \\
$\lambda_w$ & 1.0 & 1.0 \\
$\lambda_s$ & -- & 1.0 \\
\midrule
\multicolumn{3}{@{}l}{\textit{On-policy action}} \\
$\lambda_{\mathrm{act}}$ & 0.2 & -- \\
\midrule
\multicolumn{3}{@{}l}{\textit{Language distillation}} \\
$\lambda_{\mathrm{CE}}$ & 1.0 & 1.0 \\
$\lambda_{\mathrm{KL}}$ (offline) & 0.8 & 0.1 \\
$\lambda_{\mathrm{on}}$ (on-policy) & 1.0 & 0.1 \\
\bottomrule
\end{tabular}
\caption{Loss coefficients used for DriveDistill-SimLingo
and DriveDistill-OmniDrive. Dashes denote objectives
not applied.}
\label{tab:implementation_weights}
\end{table}

\subsection{DriveDistill-SimLingo}

\paragraph{Offline driving distillation.}
We use the pretrained SimLingo checkpoint
\texttt{epoch=013.ckpt} as the frozen teacher. The full offline driving configuration uses ground-truth supervision, visual feature distillation, waypoint distillation, and driving-query distillation, with respective coefficients
listed in Table~\ref{tab:implementation_weights}.

The offline configuration uses batch size $6$, learning rate
$3\times10^{-5}$ for both the vision encoder and other trainable parameters,
weight decay of $0.1$, and Adam optimization with
$(\beta_1,\beta_2)=(0.9,0.999)$.
Training uses a OneCycle scheduler with warmup
fraction $0.05$, FP16 mixed precision,
DeepSpeed ZeRO Stage 2, gradient clipping at
norm $1$, and random seed $42$.
The configuration specifies up to $30$ epochs.

For data preprocessing, we use one observation frame,
remove the bottom quarter of the camera image,
and retain $20$ route points. Image augmentation
and image-shift augmentation are each applied
with probability $0.5$. The first $10$
frames of each training sequence are skipped.

\paragraph{On-policy action distillation.}
We collect student rollouts from $30$ Bench2Drive
routes across $10$ scenario families using Traffic
Manager seeds $1$ and $2$. On-policy samples are
drawn with replacement and constitute $5\%$ of
each training epoch, with route-balanced sampling.

We select correction samples whose mean displacement
error between the student's predicted and subsequently
executed trajectories is at least $0.5$~m.
Frames with vehicle speeds below $0.1$~m/s are excluded. Speed and route waypoint
corrections use independent L1-disagreement gates
with threshold of $0.5$. We set $\lambda_{\mathrm{act}}=0.2$.

Only the driving output adaptor is updated, with
learning rate $10^{-7}$, zero weight decay, and batch
size $6$. Refinement is limited to $3{,}600$ optimizer
steps using the initial portion of a OneCycle learning-rate
schedule defined over $43{,}296$ steps. Each trainable
head tensor is constrained to a maximum relative L2
deviation of $0.5\%$ from initialization.

\paragraph{Language distillation.}
The driving model is frozen while training the
separate commentary branch using cross-entropy,
offline teacher--student KL, and on-policy KL
with the coefficients in
Table~\ref{tab:implementation_weights}.
Both KL objectives use temperature $\tau=1.0$.
On-policy student prefixes are generated greedily
with a maximum of $30$ new tokens.

We train for $10$ epochs using batch size $24$
per GPU on two GPUs, learning rate
$3\times10^{-5}$, and weight decay $0.1$.
Optimization uses a OneCycle scheduler with
warmup fraction $0.05$. Only the commentary
decoder, Perceiver resampler, and language
projection layers are updated.

\subsection{DriveDistill-OmniDrive}

\paragraph{Driving distillation.}
We use the pretrained OmniDrive checkpoint
\texttt{iter\_10548.pth} and cache teacher
features and trajectories before student training.
The five driving objectives use the coefficients
in Table~\ref{tab:implementation_weights}.
Feature and ego-state alignment use normalized MSE.
The teacher trajectory loss is linearly warmed up
over the first $5\%$ of training steps.

We use AdamW with learning rate $3\times10^{-5}$,
weight decay $0.1$, batch size $8$, and a OneCycle
scheduler with warmup fraction $0.05$.
Training is configured for $30$ epochs with
FP16 mixed precision, gradient clipping at
norm $1$, and random seed $42$.

\paragraph{Language distillation.}
The driving model is frozen during language
training. We use the OmniDrive LLaMA tokenizer
with a maximum sequence length of $192$ tokens.
The commentary decoder is first trained for
$12$ epochs using ground-truth cross-entropy with offline teacher–student KL distillation. We subsequently perform $2$ epochs of
on-policy KL distillation on student-generated
prefixes, retaining cross-entropy supervision.

The teacher's top-$64$ token probabilities and
residual vocabulary mass are cached for KL
supervision at temperature $\tau=1.0$.
The KL coefficient is warmed up over the first
$10\%$ of on-policy training steps, with
student prefixes and teacher targets refreshed
between epochs.

Language training uses AdamW with learning rate
$3\times10^{-4}$, weight decay $0.01$,
batch size $8$, and BF16 mixed precision.
The learning-rate schedule uses $5\%$ linear
warmup followed by cosine decay, with gradient
clipping at norm $1$.

\clearpage
\onecolumn

\section{Qualitative Results}
\label{sec:qualitative}

\subsection{Driving}

\begin{figure}[H]
    \centering
    \includegraphics[
        width=\textwidth,
        height=0.73\textheight,
        keepaspectratio
    ]{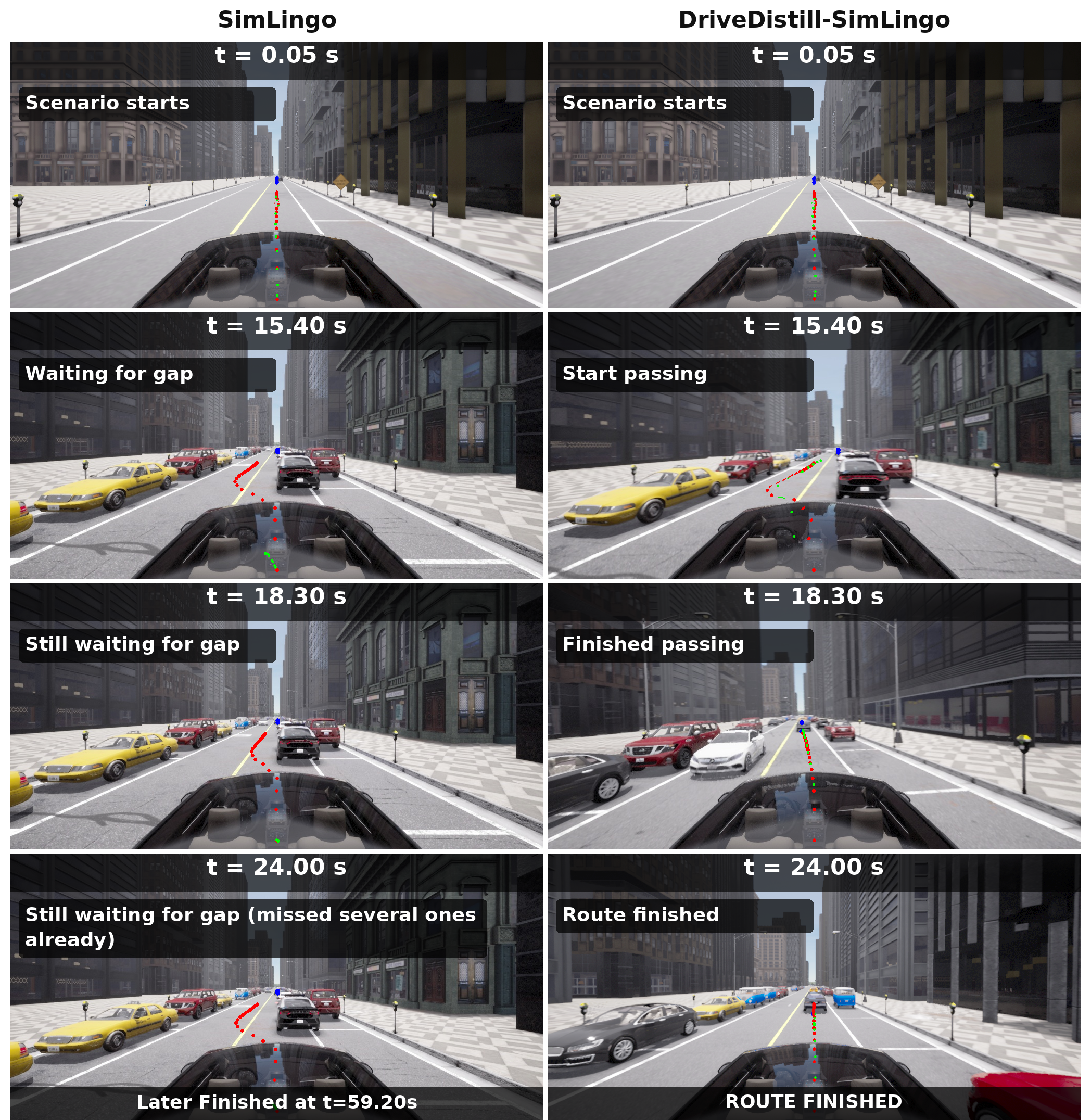}
    \par\centering\small (a) Passing an accident.
    \par
    \caption{Additional qualitative driving comparison
    of SimLingo and DriveDistill-SimLingo under various
    driving scenarios.}
    \label{fig:supp_driving_006}
\end{figure}

\begin{figure}[p]
    \centering
    \includegraphics[
        width=\textwidth,
        height=0.73\textheight,
        keepaspectratio
    ]{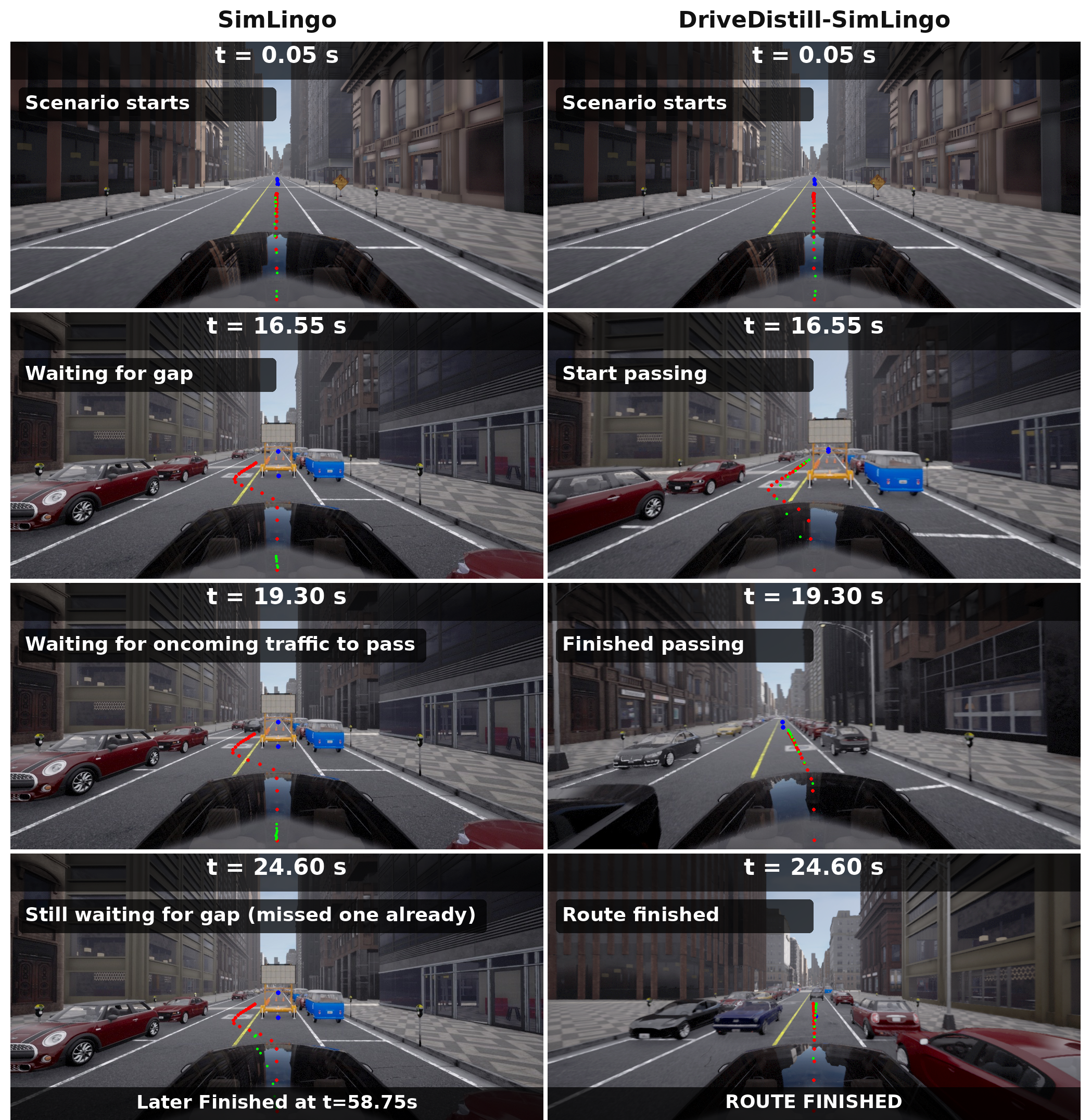}
    \par\centering\small (b) Passing a construction zone.
    \par
    \caption{Additional qualitative driving comparison
    of SimLingo and DriveDistill-SimLingo under various
    driving scenarios (continued).}
    \label{fig:supp_driving_005}
\end{figure}

\begin{figure}[p]
    \centering
    \includegraphics[
        width=\textwidth,
        height=0.73\textheight,
        keepaspectratio
    ]{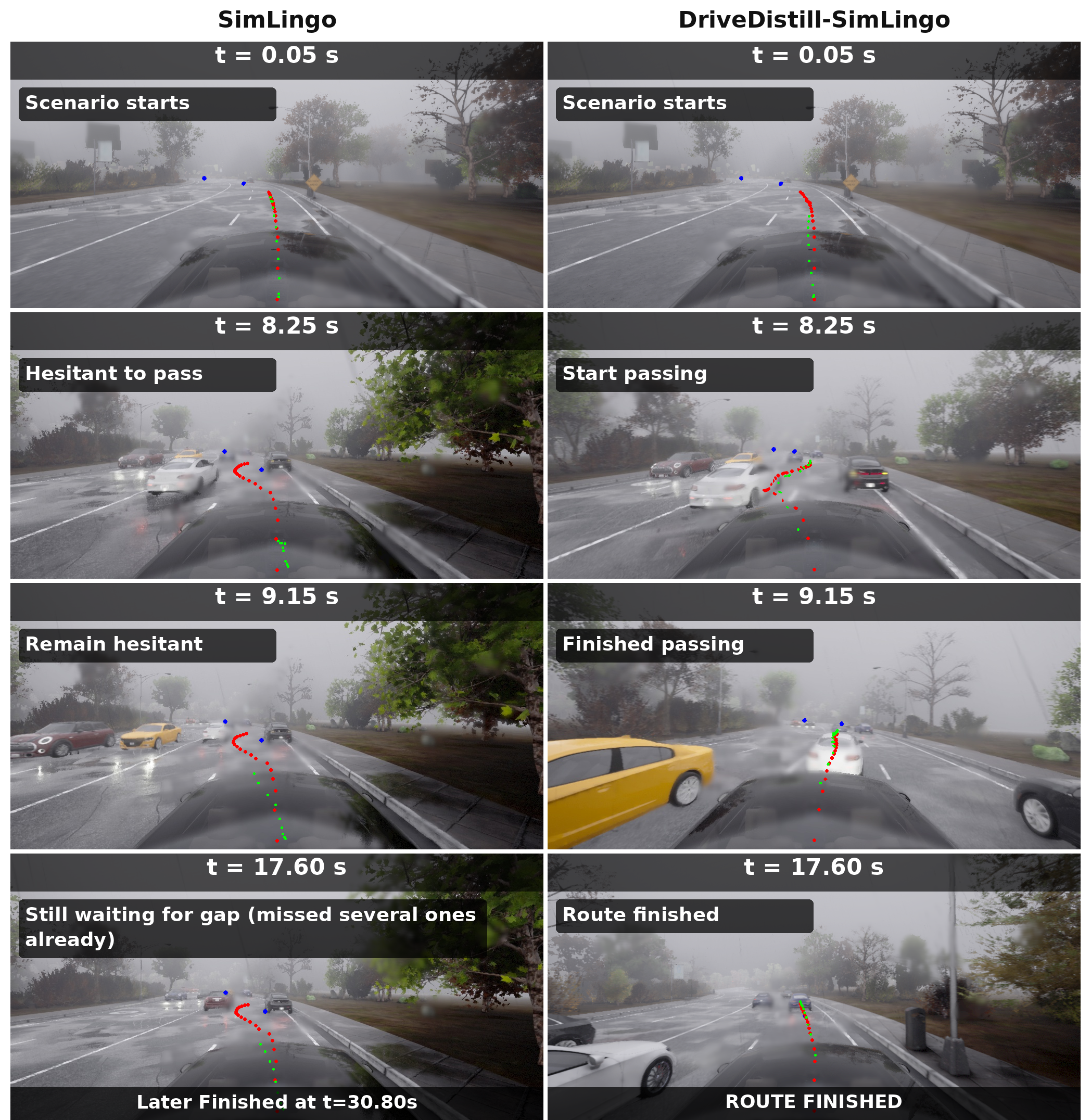}
    \par\centering\small (c) Passing a roadside hazard.
    \par
    \caption{Additional qualitative driving comparison
    of SimLingo and DriveDistill-SimLingo under various
    driving scenarios (continued).}
    \label{fig:supp_driving_169}
\end{figure}

We provide additional closed-loop driving comparisons
between SimLingo and DriveDistill-SimLingo on Bench2Drive, as shown in Figures~\ref{fig:supp_driving_006}--
\ref{fig:supp_driving_169}.
These examples illustrate how the lightweight student model enables
the ego vehicle to respond quickly to dense traffic, obstacles,
and changing road conditions.
Together, they complement the qualitative results in the
main paper by demonstrating the student's responsive driving
behavior across diverse scenarios.

\clearpage

\subsection{Commentary}

\begin{figure}[H]
    \centering
    \begin{minipage}[t]{0.48\textwidth}
        \centering
        \includegraphics[width=\linewidth]
        {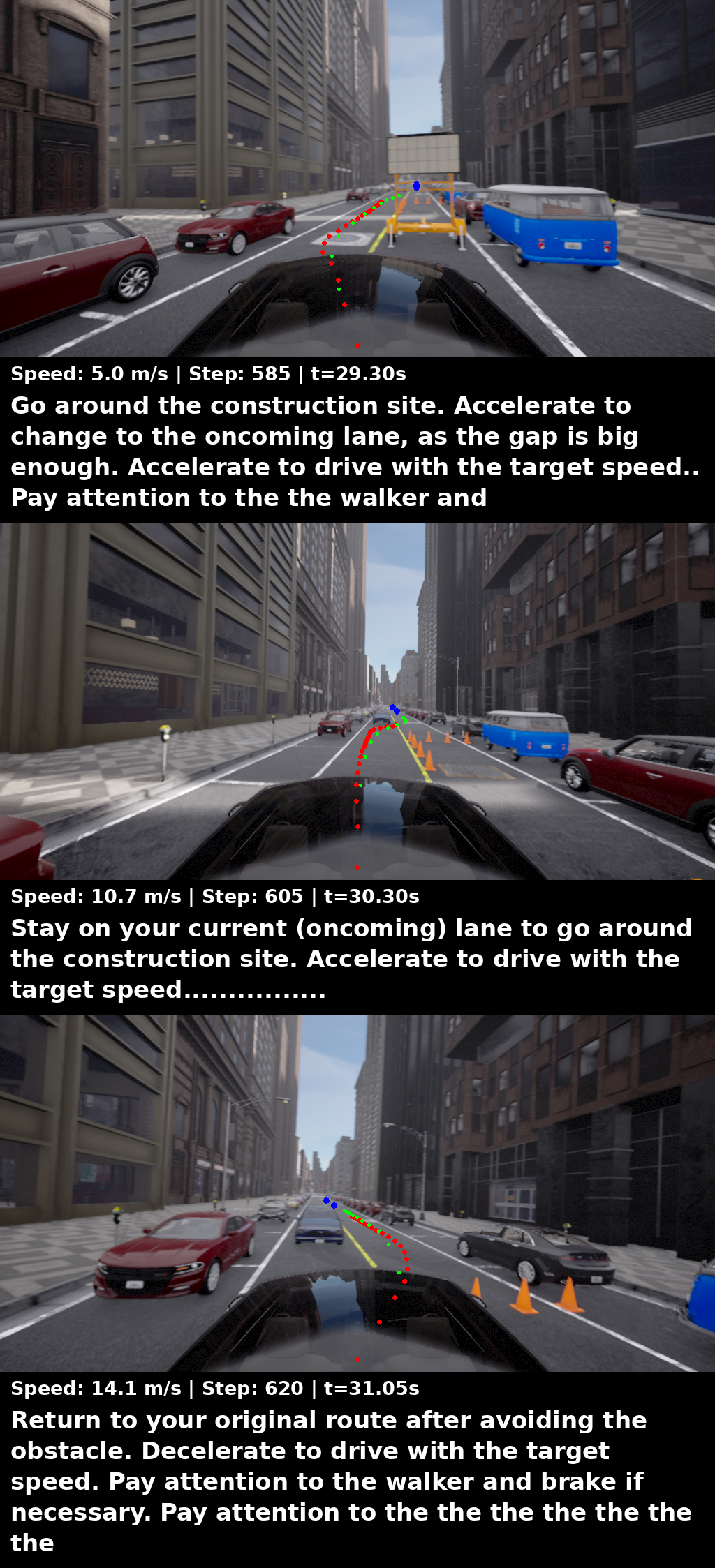}
        \small (a) Construction zone ahead.
    \end{minipage}
    \hfill
    \begin{minipage}[t]{0.48\textwidth}
        \centering
        \includegraphics[width=\linewidth]
        {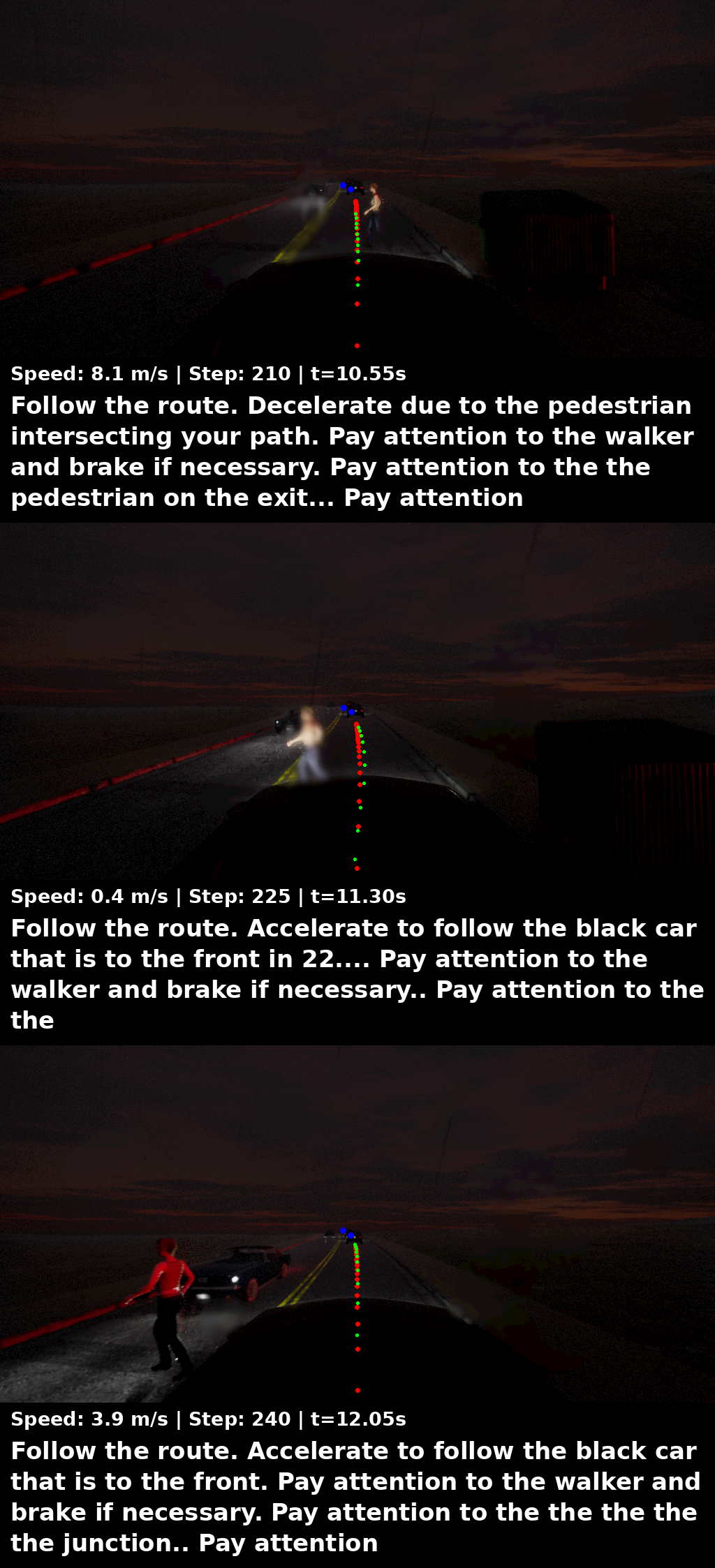}
        \small (b) Nighttime jaywalking pedestrian.
    \end{minipage}
    \caption{Additional qualitative commentary examples
    from DriveDistill-SimLingo.}
    \label{fig:supp_commentary_examples_1}
\end{figure}

\begin{figure}[p]
    \centering
    \begin{minipage}[t]{0.48\textwidth}
        \centering
        \includegraphics[width=\linewidth]
        {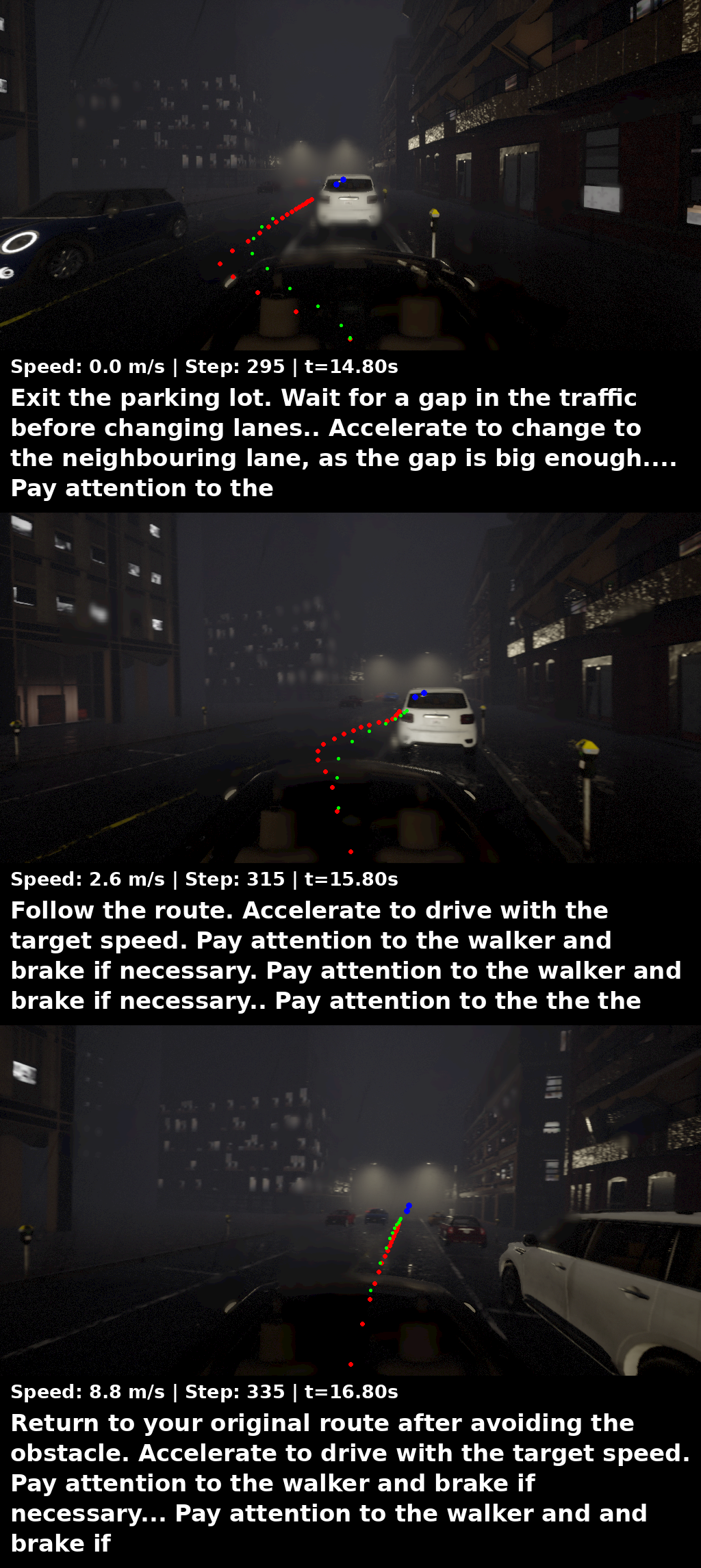}
        \small (c) Nighttime parking exit.
    \end{minipage}
    \hfill
    \begin{minipage}[t]{0.48\textwidth}
        \centering
        \includegraphics[width=\linewidth]
        {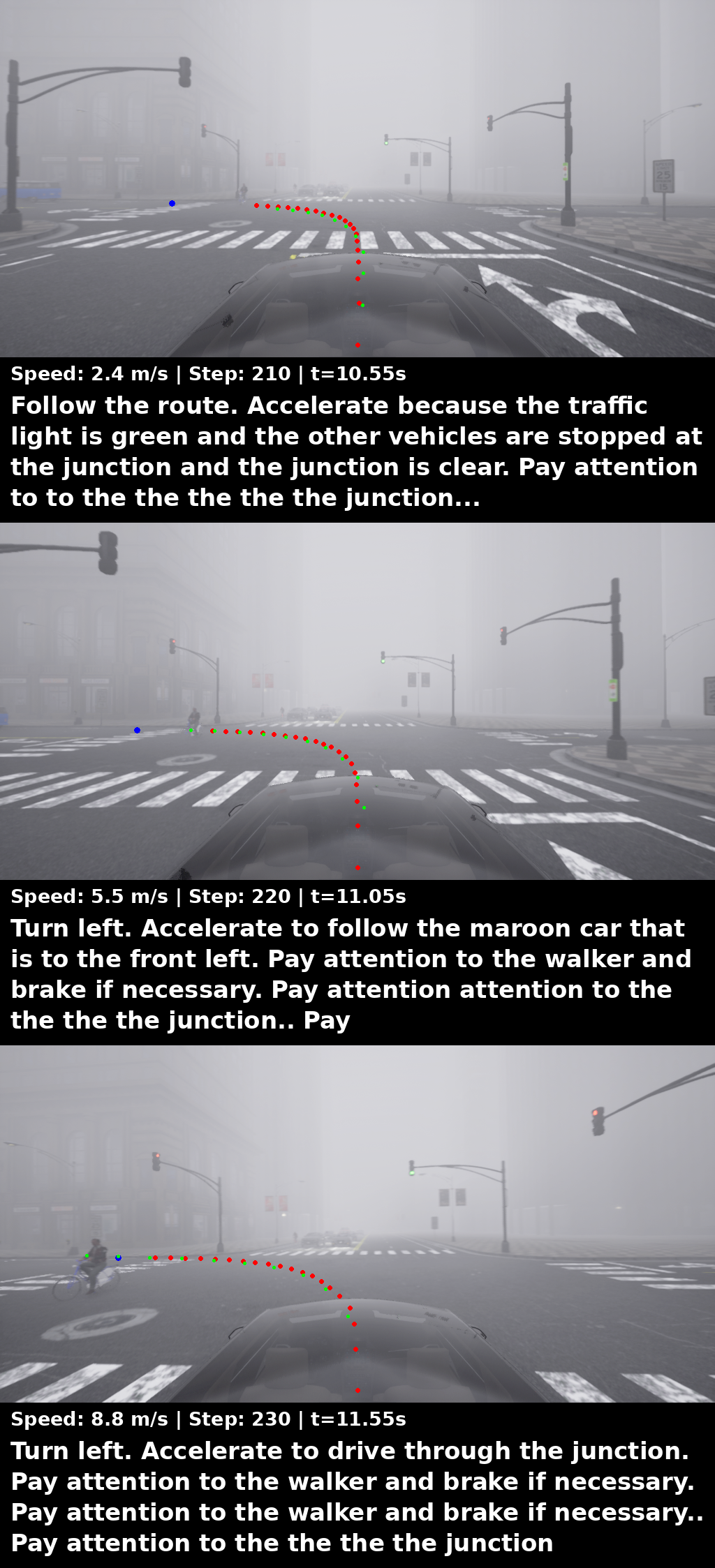}
        \small (d) Left turn at a foggy intersection.
    \end{minipage}
    \caption{Additional qualitative commentary examples
    from DriveDistill-SimLingo (continued).}
    \label{fig:supp_commentary_examples_2}
\end{figure}

\begin{figure}[p]
    \centering
    \begin{minipage}[t]{0.48\textwidth}
        \centering
        \includegraphics[width=\linewidth]
        {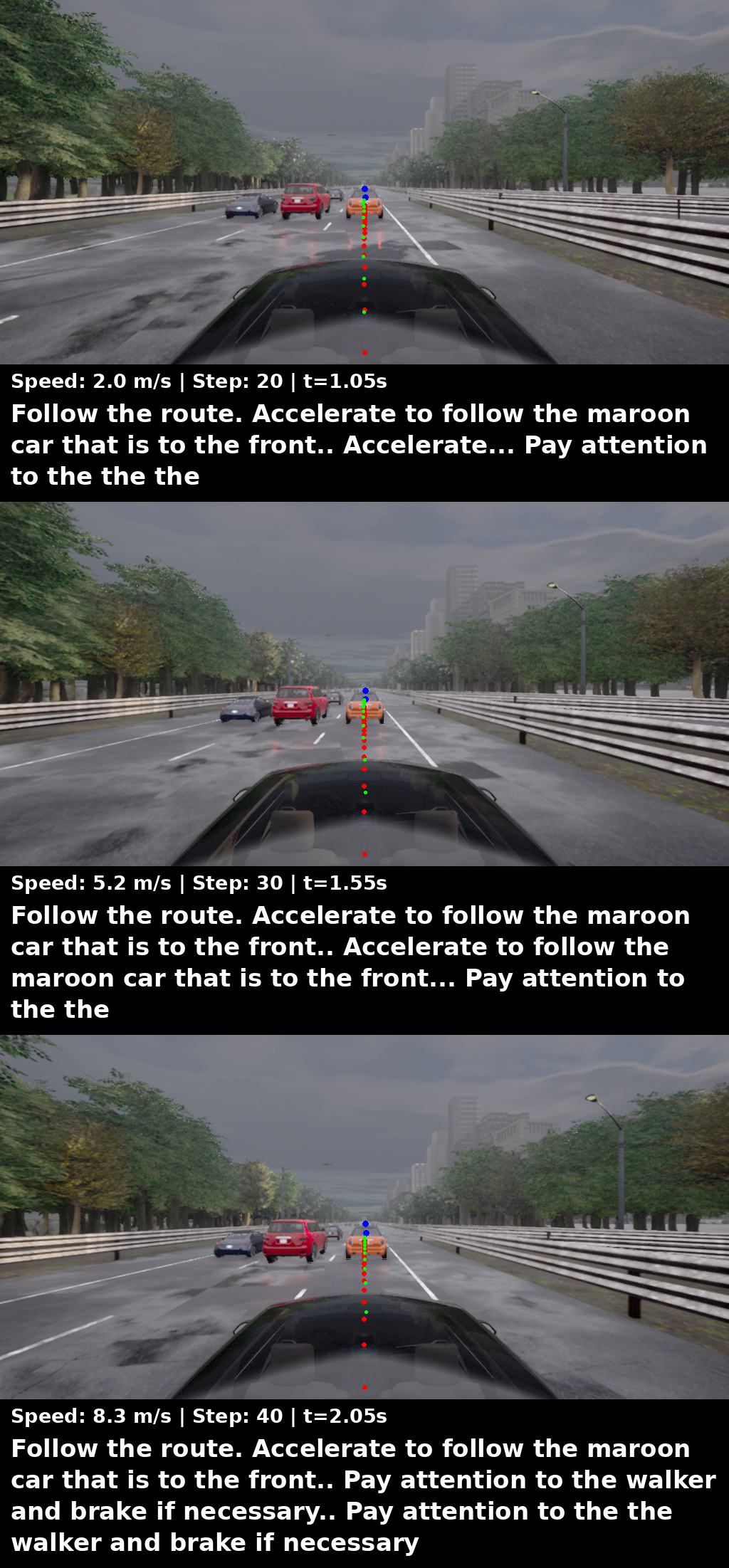}
        \small (e) Rainy highway driving.
    \end{minipage}
    \hfill
    \begin{minipage}[t]{0.48\textwidth}
        \centering
        \includegraphics[width=\linewidth]
        {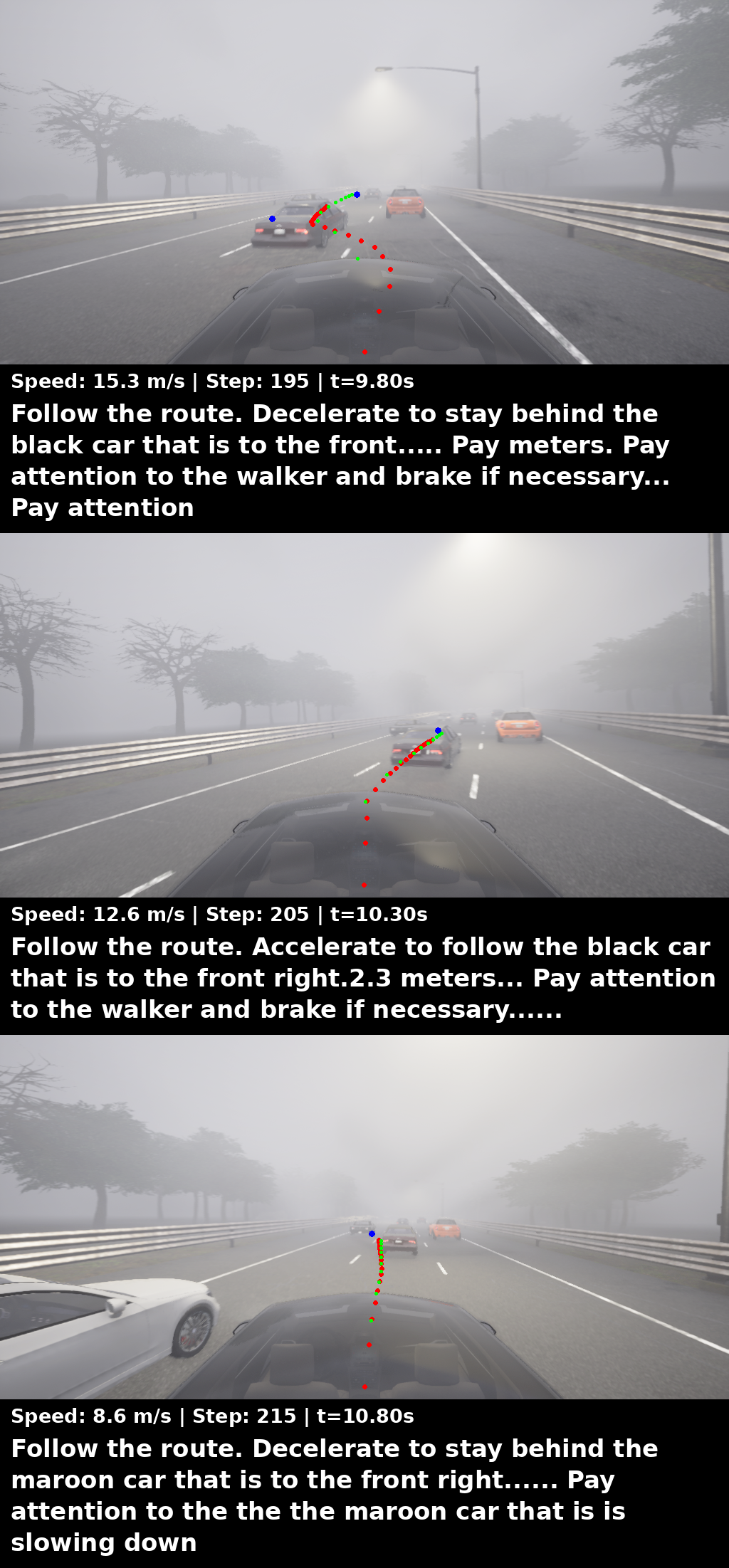}
        \small (f) Foggy highway lane changing.
    \end{minipage}
    \caption{Additional qualitative commentary examples
    from DriveDistill-SimLingo (continued).}
    \label{fig:supp_commentary_examples_3}
\end{figure}

\begin{figure}[p]
    \centering
    \begin{minipage}[t]{0.48\textwidth}
        \centering
        \includegraphics[width=\linewidth]
        {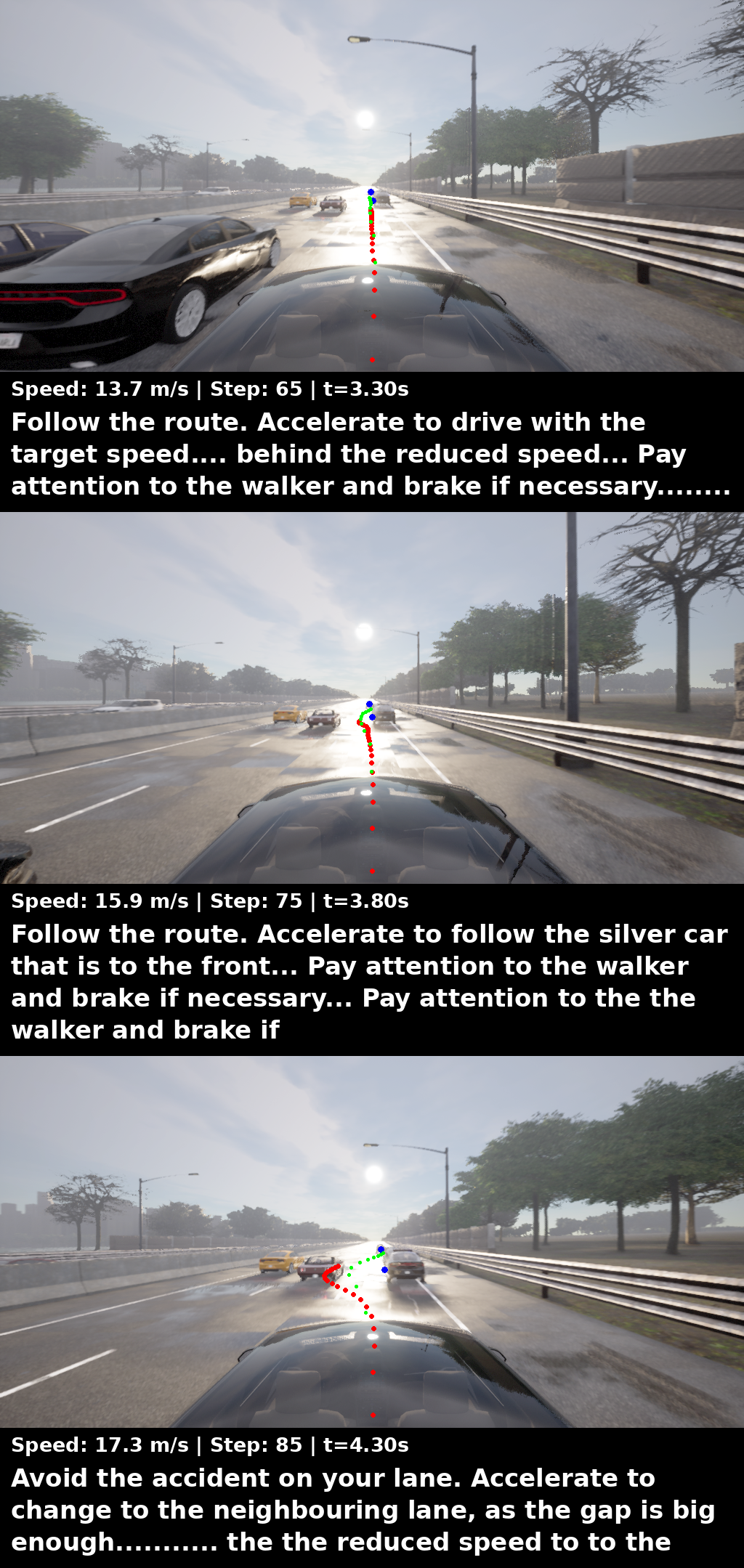}
        \small (g) Passing an accident.
    \end{minipage}
    \hfill
    \begin{minipage}[t]{0.48\textwidth}
        \centering
        \includegraphics[width=\linewidth]
        {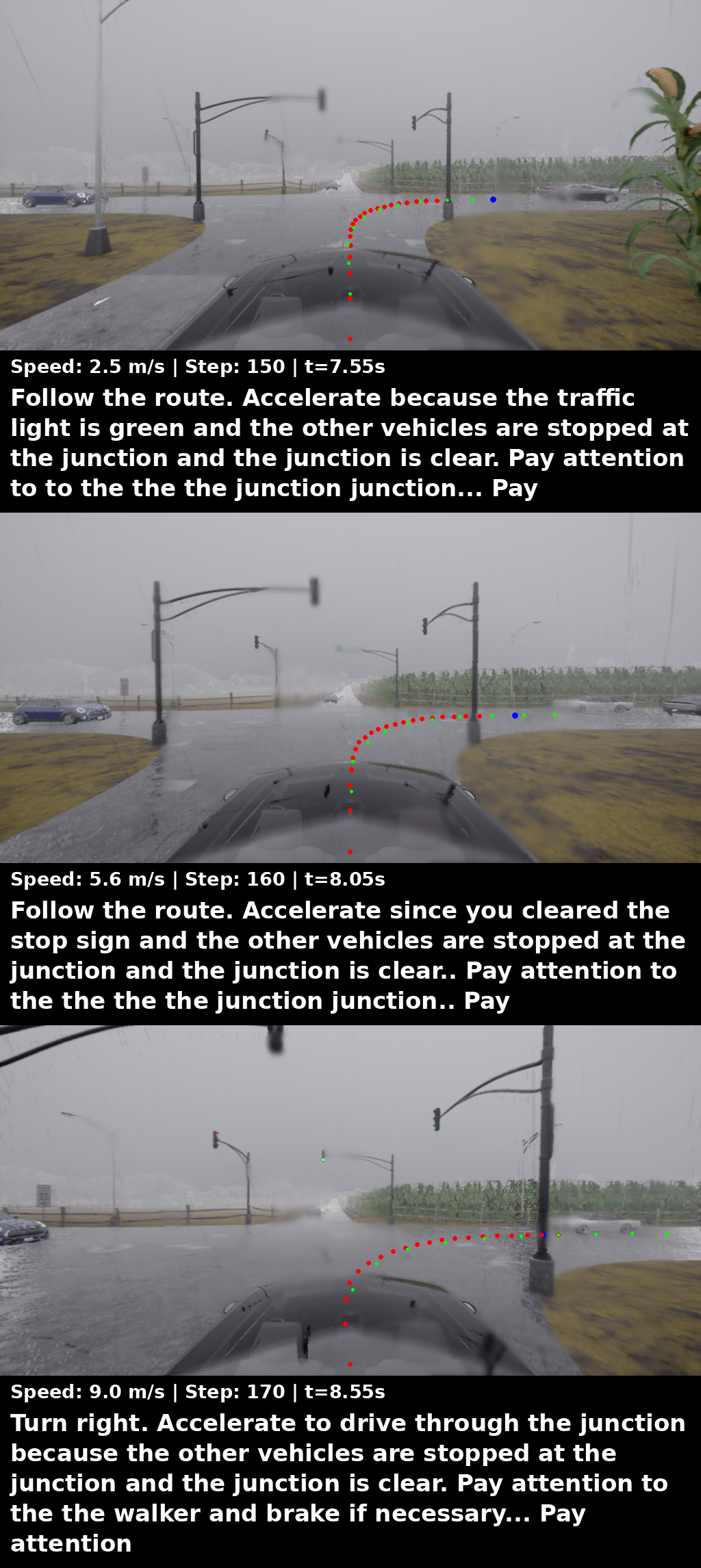}
        \small (h) Right turn at a rainy intersection.
    \end{minipage}
    \caption{Additional qualitative commentary examples
    from DriveDistill-SimLingo (continued).}
    \label{fig:supp_commentary_examples_4}
\end{figure}

We present additional post-hoc driving commentary generated
by DriveDistill-SimLingo across diverse driving scenarios, as shown in Figures~\ref{fig:supp_commentary_examples_1}--
\ref{fig:supp_commentary_examples_4}.
The examples cover challenging road conditions, pedestrian
interactions, and diverse weather and lighting conditions, including rain, fog,
and nighttime driving.
Each example shows predicted waypoints alongside the
corresponding generated commentary.
We preserve the raw model outputs without modification.

\clearpage

\clearpage

\clearpage

\end{document}